%% file: main.tex
\documentclass[10pt,twocolumn,letterpaper]{article}

\usepackage[pagenumbers]{cvpr}

\definecolor{cvprblue}{rgb}{0.21,0.49,0.74}
\definecolor{darkgreen}{rgb}{0.17,0.52,0.58}
\definecolor{darkred}{rgb}{0.60,0.15,0.45}

\usepackage{multibib}
\newcites{supp}{References}
\usepackage[pagebackref,breaklinks,colorlinks,allcolors=cvprblue]{hyperref}
\usepackage{graphicx}
\usepackage{arydshln}
\usepackage{pifont}
\usepackage{colortbl}
\usepackage{fontawesome5}
\usepackage{booktabs}
\usepackage{color}
\usepackage{multirow}
\usepackage[table]{xcolor}

\def\modelname{Adversa-Plan}

\usepackage{float}
\floatstyle{ruled}
\newfloat{algorithm}{tbp}{loa}
\floatname{algorithm}{Algorithm}

\usepackage{bm}

\title{Abductive Real-Crash Elicitation for Egocentric Safe Planning}

\author{
Lei-lei Li$^{1,2}$,
Yibo Yuan$^{1}$,
Xu Zhang$^{1}$,
Haojie Wei$^{1}$,
Haitao Qian$^{1}$,
Hao-wen Wang$^{2}$\\
Liting Jiang$^{2}$,
Xuefeng Jiang$^{2}$,
Ke Wang$^{2}$,
Junbin Xiao$^{3}$,
Jianwu Fang$^{1\dagger}$\\[3pt]
{\small
$^{1}$Xi'an Jiaotong University \quad
$^{2}$KargoBot AI Lab \quad
$^{3}$University of Science and Technology of China}\\[3pt]
{\small
\textbf{Code:}
\href{https://github.com/K2026AI/ADVersa_Plan}
{https://github.com/K2026AI/ADVersa\_Plan}}
}

\usepackage{etoolbox}
\makeatletter
\patchcmd{\@maketitle}
    {\vspace*{24pt}}
    {\vspace*{14pt}}
    {}{}
\patchcmd{\@maketitle}
    {\vspace*{12pt}}
    {\vspace*{8pt}}
    {}{}
\makeatother

\begin{document}
\maketitle

\begin{abstract}
The pursuit of zero accidents has always been the relentless goal of self-driving systems. Recent efforts are almost immersed in long-tailed and safety-critical scenarios, learning defensive driving strategies via self-reflection on failures generated by synthetic perturbations. Nevertheless, these perturbations often lack real-world crash causality, producing seemingly dangerous actions that can lead the planner to misattribute failures. This mismatch can undermine reflection and even cause safety paradoxes such as excessive braking in benign situations. Thus, we extract causal hypotheses from real egocentric crash videos and propose \textbf{\modelname}, formulating \underline{a}b\underline{d}ucti\underline{ve} \underline{r}eal-cra\underline{s}h elicit\underline{a}tion for egocentric safe \underline{plan}ning. Specifically, we leverage egocentric crash videos, pairing the crash cause, category, and prevention descriptions to initialize a planning-guided crash memory, which is then updated via abductive revision to elicit the crash-prone risky-action injection for counterfactual closed-loop planner optimization. We also endow the crash memory with a self-evolving capacity during inference for cross-scenario test adaptation. Evaluations on multiple challenging benchmarks show that \modelname~obtains the state-of-the-art performance and elevates causal interpretability of risky driving situations.
\end{abstract}

\section{Introduction}
\label{sec:intro}

Recent autonomous driving research is moving toward driving systems that increasingly use foundation models for scene understanding, interaction reasoning, and motion planning within a unified decision loop~\cite{peng2025counterfactualvla,yuan2026autodriver2,zhang2026cognidrive,xing2026drivevla}. These efforts identify safety-critical patterns and make self-reflection a core capability to improve driving safety.
\begin{figure}[t]
  \centering
  \includegraphics[width=\linewidth]{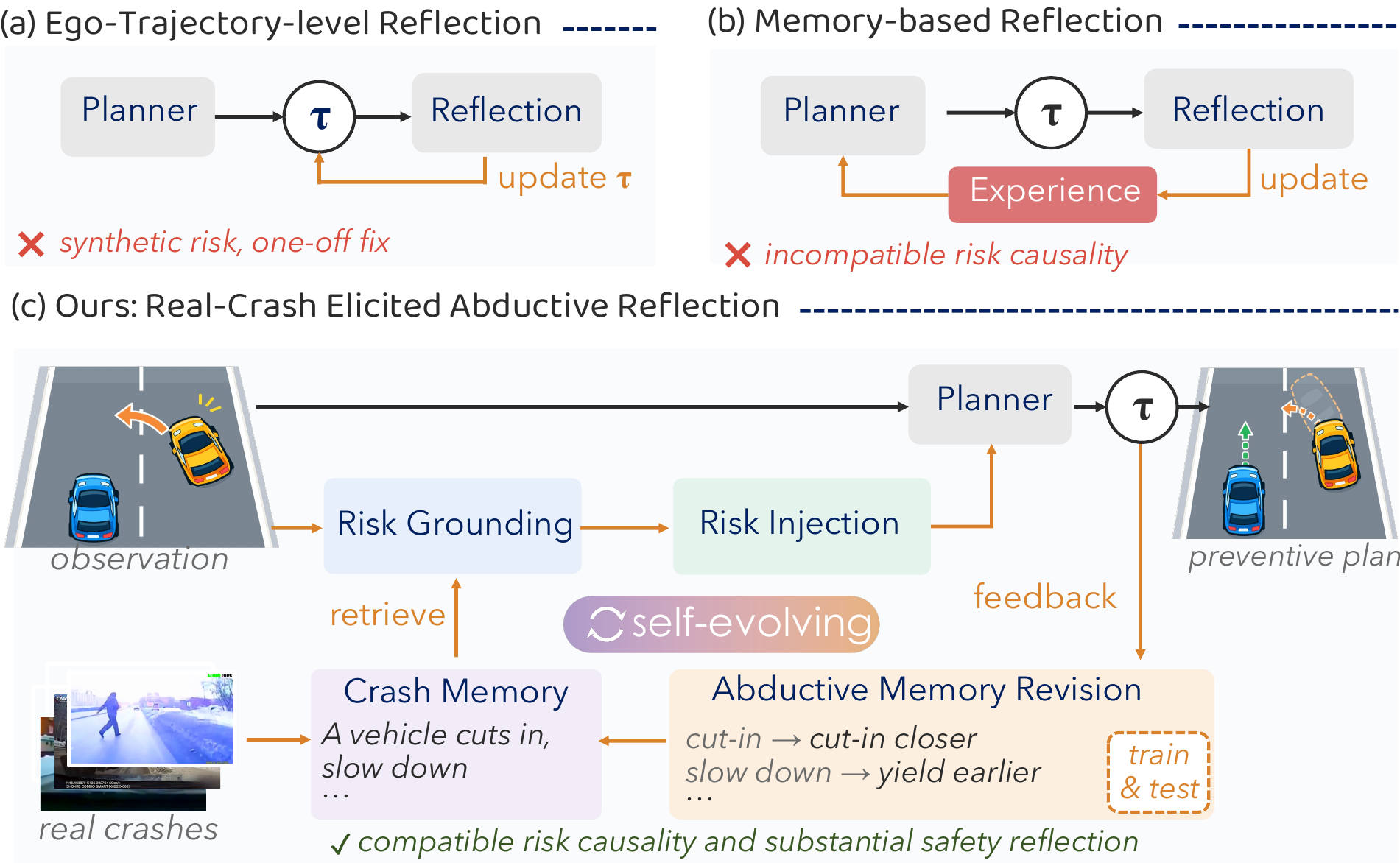}
  \caption{\textbf{Reflection modes for driving planning.} (a) Ego-trajectory-level reflection \emph{revises} the current ego trajectory. (b) Memory-based reflection \emph{updates} driving experience with more conditions. (c) \modelname~\emph{grounds} and \emph{evolves} the real crash memory for crash elicited safety reflection.}
  \label{fig1}
  \vspace{-1em}
\end{figure}

If accidents and hazardous conditions can be identified in time, a driving planner can intervene before conflicts become unavoidable. However, such a hypothesis is hard to achieve, and encountering every possible risk is infeasible. This motivates the injection of relevant and risky ego-actions into current scenes before they occur, allowing planners to learn preventive responses. This facilitates self-reflection of decision failures in driving planners, and mainly develops into \emph{ego-trajectory level reflection} (Fig.~\ref{fig1}(a)) and \emph{memory-based reflection} (Fig.~\ref{fig1}(b)). The former type identifies or constructs unsafe motions and revises the current ego-trajectory~\cite{li2026discrete,wang2026reflectdrive}. The latter accumulates the previous failure experience with more conditions and retrieves it for later decisions~\cite{wen2024dilu,ma2025leapvad,yang2026evoad,xing2026drivevla}. 

The above reflection types improve immediate correction or experience reuse. However, risk supervision is commonly derived from planner failures, perturbed expert trajectories, or driving experience, rather than the causal structure observed in real crash-prone scenarios. Hence, injected risk actions may resemble a failure in motion while having mismatched failure-cause interpretation, even creating new safety paradoxes, \emph{i.e.}, inducing \textbf{superficial reflection} and \textbf{causal incompatibility} of injected actions. 
Apparently, addressing this deadlock requires 1) \emph{substantial safety reflection} and 2) \emph{compatible causality alignment} of risky actions. 

Real-world traffic accidents~\cite{DBLP:journals/tits/FangYQXY22,yao2022dota,DBLP:journals/pami/LiFXYLXLC26} imply natural \textbf{normal-to-crash causality} by preserving road agents, spatial relations, and behavior evolution during actual failures. This work extracts causal hypotheses from extreme accidents to address the above deadlock. However, these offline-collected open-loop crash scenes differ from closed-loop planning scenarios~\cite{DBLP:conf/nips/DaunerHLWHY0GI024,DBLP:conf/icra/KarnchanachariG24}. After all, most traffic accidents that can be collected currently are not real accident scenarios involving autonomous driving. The same causal behavior may be harmless in one scene but hazardous in another, making the crash-causality generalization difficult. Therefore, we derive the \emph{nonmonotonic reasoning}~\cite{cox1986causes} to infer the minimum number of actual causes in planning reflection, tackled by the \emph{abduction} mechanism~\cite{kakas1992abductive}, to make the reflection ground the most possible real crash causes and progressively align the real crash-causality to risky actions. 

In this regard, we propose \textbf{\modelname}, formulating abductive real-crash elicitation for egocentric safe planning. It contains following phases: \ding{182} \emph{Planning-guided crash memory initialization} (\S\ref{sec:crashm}) distills real egocentric accident videos into memory entries aligned with the evolution of textual normal-to-crash cause-effect causality. \ding{183} \emph{Crash causality elicited planner optimization} (\S\ref{sec:planning}) injects risky actions aligned with the real-crash causality to form a counterfactual triple-action set, which forms prevention-guided action supervision. \ding{184} \emph{Abductive crash memory entry revision} (\S\ref{sec:ara}) traces each ineffective intervention to its originating entry and updates its action causality. \ding{185} \emph{Inference-time crash-memory evolution} (\S\ref{sec:reflection}) continues abductive revision during inference for cross-scenario test adaptation. 
This loop leverages the real crash causality to elicit the driving planner to imagine the most extreme crash situation in reflection, and also facilitates a more causally compatible risky action injection, whose feedback, in turn, sharpens the next reflection. As illustrated in Fig.~\ref{fig1}(c), \modelname~identifies a ``\emph{cut-in closer than imagined}'' as the likely cause of a failed action and refines crash memory to support ``\emph{yield earlier}''. 
In summary, our contributions are threefold. 
\begin{itemize}[leftmargin=*]
    \item We propose \modelname, a planning-oriented crash memory that connects offline crash knowledge with online planning adaptation.
    \item We introduce abductive reflection to trace risky actions to memory entries with grounded normal-to-crash causality, enabling online risk monitoring and safety assurance.
    \item We enable continuous crash-memory evolution during inference. Extensive experiments demonstrate the effectiveness of \modelname\ and the improved causal interpretability of driving planners.
\end{itemize}

\section{Related Work}

\subsection{World Action Models for Safe Driving}

Building on world foundation models~\cite{wan2025wan,agarwal2026cosmos}, world action models (\textbf{WAMs}) have emerged as a fundamental paradigm for autonomous driving~\cite{chen2025drivinggpt,zhu2026astra}.
Some WAMs couple explicit video prediction with motion planning~\cite{zhang2025epona,zeng2026futuresightdrive,yuan2026suv}, which incurs substantial computational cost~\cite{xia2026drivelaw,gui2026bridging}. Latent and JEPA-based WAMs instead predict future representations directly for efficient action learning~\cite{assran2025v,wang2026drive,wang2026wa}. However, these WAMs are mostly trained to imitate normal driving logs, where unsafe behaviors and their consequences are rarely exposed. To supply failure supervision, recent methods learn from hard-negative trajectories~\cite{wang2026beyond}, impose safety guidance on generative planners~\cite{sural2026drivesafer}, self-correct unsafe motion tokens~\cite{guo2026correctionplanner}, or expose world models to hazardous behaviors for risk-aware rollouts~\cite{sun2026risk}. Although such supervision makes failures explicit, trajectory- or action-level supervision has limited grounding in the causal behaviors and scene conditions.

\subsection{Reflection Mechanisms in Autonomous Driving}

The above limitation promotes human-like reflection to examine and revise unsafe decisions, mainly via \emph{trajectory-level} and \emph{memory-based reflection}.
The former type critiques the current plan with scene-specific safety feedback, \emph{e.g.}, self-reflective chain-of-thought~\cite{yuan2026autodriver2}, counterfactual reasoning~\cite{peng2025counterfactualvla}, intention checking~\cite{chen2026irrdrive}, and iterative editing of unsafe trajectory tokens~\cite{li2026discrete,wang2026reflectdrive}. Such corrections are bound to the current ego-trajectory and rarely retain the hazardous behaviors and conditions.
\emph{Memory-based reflection} instead stores lessons from past decisions for later retrieval~\cite{wen2024dilu,mao2024agentdriver,ma2025leapvad}, and is extended to cooperative driving~\cite{cui2026coopreflect}, post-hoc trajectory refinement~\cite{yang2026evoad}, and failure-aware memory over road structure and agent interactions~\cite{xing2026drivevla}. Yet, such experience mostly stems from the planner's own failures and is retrieved by scene similarity, which cannot tell whether a remembered risk arises from the same hazardous behavior or its causal conditions.

\begin{figure*}[!t]
  \centering
\includegraphics[width=\linewidth]{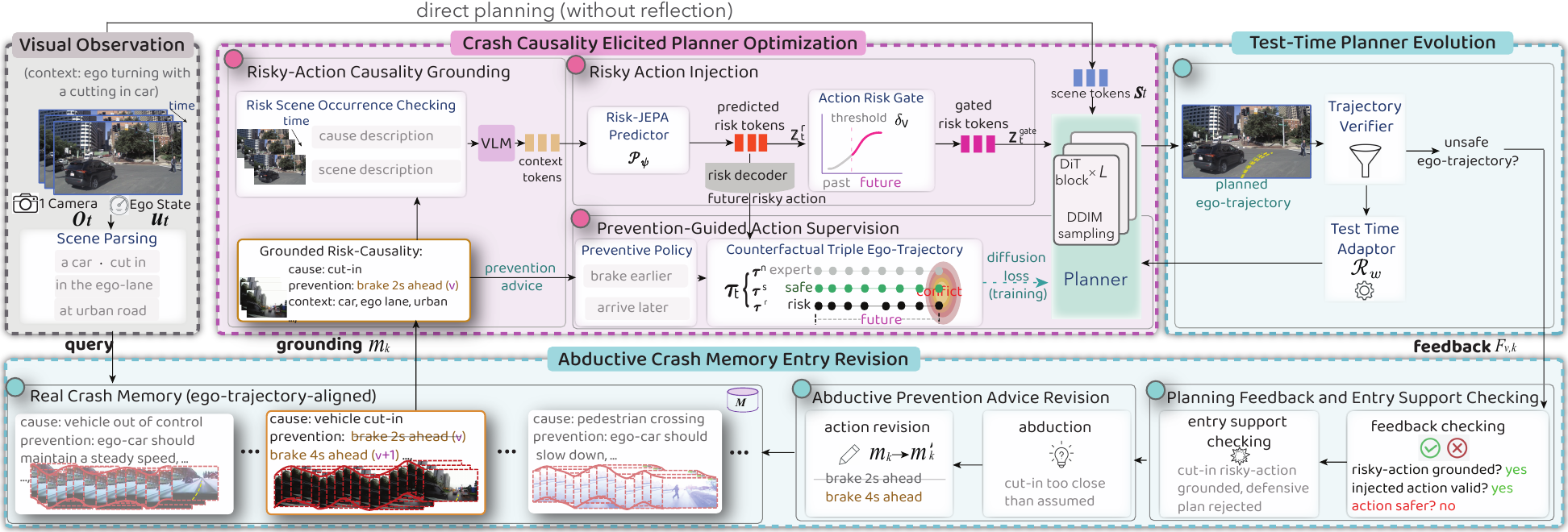}
 \caption{Overall framework of \textbf{\modelname.}
At the reflection round $v$, the crash memory $\mathcal M_v$ is fixed during planning and feedback collection. Given observation $\bm O_t$ and ego state $\bm u_t$, risky-action causality grounding retrieves a candidate entry $m_k$ in $\mathcal M_v$ and checks its scene compatibility. For a grounded entry, the Risk-JEPA predictor $\mathcal P_\psi$ generates risk tokens $\bm Z_t^{r}$, whose injection into the DiT planner is controlled by the action risk gate. Meanwhile, the counterfactual triplet $\mathcal T_t=(\bm\tau_t^{n},\bm\tau_t^{r},\bm\tau_t^{s})$ provides supervision with preventive plans. The verifier evaluates the unsafe ego-trajectory and aggregates feedback $\mathcal F_{v,k}$ to identify incompatible entries. Abductive reflection infers the most plausible explanation and revises the implicated component of $m_k$ to obtain $m_k'$. Accepted revisions update the memory to $\mathcal M_{v+1}$ for the next reflection round. At the inference stage, verifier-accepted preventive trajectories supervise the test-time adapter $\mathcal R_\omega$.}
 \label{fig:method}
 \vspace{-0.5em}
\end{figure*}

\subsection{Abductive Reasoning in Driving Scenes}

Abductive reasoning infers the most plausible explanation for incomplete observations~\cite{dai2018tunneling}. Visual abductive reasoning recovers hidden events and causal structures from images and videos~\cite{hessel2022abduction,liang2022visual,le2025finding}, while abductive learning bridges neural perception with symbolic knowledge and rectifies inconsistent predictions by abductive reflection~\cite{DBLP:conf/nips/DaiX0Z19,DBLP:conf/aaai/HuD0Z25}.
In driving scenes, abduction infers unobserved dynamics such as occluded objects and motion~\cite{suchan2025asp}, and hypothesizes hazards from visible road agents for risk anticipation~\cite{charoenpitaks2024exploring}. When a crash is observed, abductive learning further recovers missing near-crash events and grounds causal road agents~\cite{DBLP:journals/corr/abs-2212-09381,DBLP:journals/pami/LiFXYLXLC26,li2025causal}.
However, these efforts mainly explain observed or anticipated risks for perception, while abduction for planning remains under-explored. 

\section{Methodology}
\label{sec:pb}
Because of the scarcity of long-tailed and safety-critical scenarios, current popular planners begin to inject the imagined action failures into the decision loop to enhance the safety reflection~\cite{wang2026beyond,sun2026risk,tian2026safealign}. Nevertheless, as mentioned, the injected risky actions may mismatch the actual risk causality. This work advocates \emph{abductive reflection} to recall the possible causes of risky actions and prefers the planner to imagine the most extreme crash situation in safety reflection elicited by real crash knowledge.  

Unlike classical abductive reflection on fixed background knowledge~\cite{DBLP:conf/nips/DaiX0Z19,DBLP:conf/aaai/HuD0Z25}, at the $v^{th}$ round of reflection, \modelname~instantiates $\mathcal M_v$ with $K_v$ entries as an evolving crash memory built from egocentric traffic accidents. Each entry $m_k=(c_k,p_k,d_k)$ associates an accident cause $c_k$, preventive advice $p_k$, and scene context $d_k$ (\emph{e.g.}, weather, critical object, and risk region). The normal-to-crash causality within each entry grounds reflection to inject causality-compatible risky actions. We specialize $\mathcal A_{\mathrm{abd}}(,)$ as an abductive reflector to infer the most plausible explanation of the incompatibility risk-action from feedback.

Certainly, the incompatible risky action injection or an unsuitable preventive response occurs occasionally. To avoid missing risk situations, at the $v^{th}$ round of reflection, we perform scene parsing on the egocentric video observation $\bm{O}_t$ at time $t$, and query the real crash memory entries $\mathcal{M}_{v}$ to ground the possible risk-causality (critical object behavior, crash cause, prevention advice, etc.). If the risk situation is encountered, we launch $\mathcal A_{\mathrm{abd}}(,)$ to check the planning feedback $\mathcal{F}_{v,k}$ conditioned by the grounded $k^{th}$ crash memory entry $m_k$ and revise $m_k$ to $m'_k$ when meeting unsuitable preventive responses. With $\bm{O}_t$ and the ego-state $\bm{u}_t$, \modelname~outputs ego-trajectory $\bm{\tau}_t\in\mathbb R^{H\times3}$ containing future ego positions and headings. This is formulated as:
\begin{equation}
\bm\tau_t=f_\theta(\bm O_t,\bm u_t\mid\mathcal M_v),
m'_k=\mathcal A_{\mathrm{abd}}(m_k,\mathcal F_{v,k}).
\label{eq:rc_reflection}
\end{equation}

Fig.~\ref{fig:method} depicts the pipeline of \modelname. The key components are the crash causality-elicited planner optimization, abductive crash memory entry revision, and test-time planner evolution. Certainly, all of these components are based on real crash memory $\mathcal{M}_{v}$ in each round.

\subsection{Planning-Guided Crash Memory Initialization}
\label{sec:crashm}

Due to the scarcity of real crash datasets with accurate ego-state, offline egocentric traffic accident videos are the first choice to form the real crash memory for egocentric planning. Yet, the case-specific accident descriptions obscure shared causes with cross-scene varying risks, making the direct grounding of risk-causality ambiguous. Therefore, we aggregate the crash memory entries to eliminate the cause ambiguity and align them with the estimated ego-action facilitated by the advanced 3D reconstruction technique. 

\begin{figure}[t]
 \centering
\includegraphics[width=\linewidth]{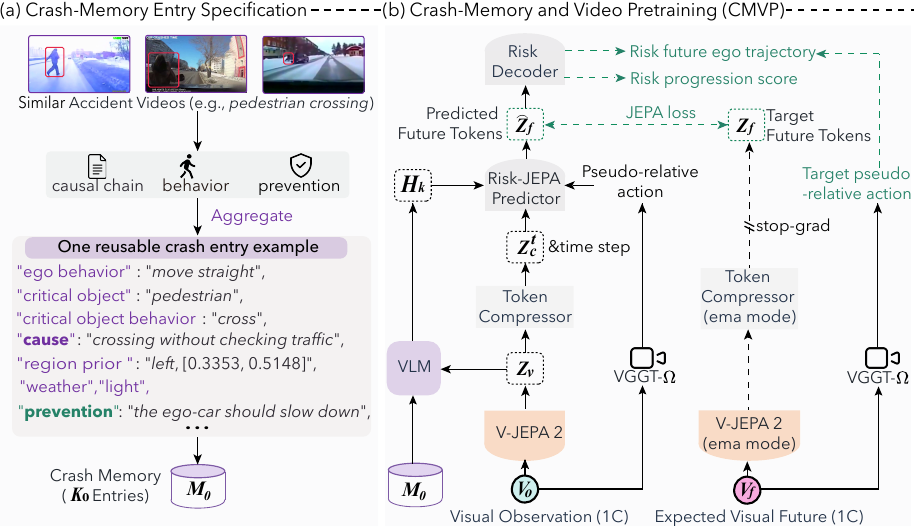}
 \caption{\textbf{The details of crash entry and CMVP.}
(a) Similar c videos are aggregated into $\mathcal M_0$ with $K_0$ reusable crash-memory entries.
(b) CMVP aligns crash entries with risk evolution via latent future prediction, where ``ema-mode'' denotes exponential moving average~\cite{tarvainen2017mean}, and ``1C''--a single front-view camera.}  \label{fig:cmvp}
\vspace{-0.5em}
\end{figure}

\vspace{0.25em}
\noindent\textbf{Crash Memory Entry Aggregation.}
To reduce crash case ambiguity, we use Qwen3VL-32B~\cite{yang2025qwen3} to group $4,629$ ego-car-involved crash videos in the MM-AU dataset ~\cite{DBLP:journals/pami/LiFXYLXLC26} by causal chain, behavior, and prevention advice into $\mathcal{M}_0$ with $K_0$ entries, detailed in Fig.~\ref{fig:cmvp}(a).

\vspace{0.25em}
\noindent\textbf{Latent Alignment of Memory Entry with Ego-Action.}
To fulfill the alignment of crash memory entry with ego-motion, we first use VGGT-$\Omega$~\cite{wang2026vggtomega} to obtain ego-motion over the observed segment $\bm V_o$ of $H$ time steps and the future segment $\bm V_f$ of $T$ time steps. Because VGGT-\(\Omega\) cannot recover absolute scale ego-motion, we transform the generated ego-motion into observed pseudo-relative actions $\bm a_o$ and future pseudo-relative actions $\bm a_f$ by normalizing displacements with the median step length. They allow crash memory and video pretraining (CMVP) to learn risk evolution without being constrained by absolute motion scale. 

As shown in Fig.~\ref{fig:cmvp}(b), CMVP learns how the risky ego-action is associated with a crash memory entry in the observed scene. To make pretraining efficient and effective, we use V-JEPA 2 ($\mathcal{E}$)~\cite{assran2025v} to represent latent scene tokens $\bm Z_v$ for $\bm V_o$ and compress them to $\bm Z_c^t$ through a learnable query token compressor $f_\phi$. To correlate multimodal crash knowledge to the ego-action, we use Qwen3VL-8B~\cite{yang2025qwen3} to combine the crash cause $c_k$ and scene context $d_k$ with $\bm Z_v$ into the crash condition $\bm H_k$. $\bm Z_c^t$ and $\bm H_k$ are fed into a Risk-JEPA predictor $\mathcal P_\psi$ to predict future state tokens $\hat{\bm Z}_f$ conditioned by the observed pseudo-ego-actions $\bm a_o$. The future frames $\bm V_f$ provides the supervision through V-JEPA 2 branch ($\bar{\mathcal E}$) with exponential moving average (EMA):
\begin{equation}
\hat{\bm Z}^{f}=\mathcal P_\psi\big(\bm H_k,f_\phi(\bm Z_v),\bm a_o\big),
\bm Z^{f}=\operatorname{sg}(f_{\bar\phi}\big(\bar{\mathcal E}(\bm V_f)\big)),
\label{eq:prediction}
\end{equation}
where $f_{\bar\phi}$ is EMA copy of $f_\phi$, and $\operatorname{sg}(.)$ denotes stop-gradients to avoid representation collapse~\cite{bardes2024revisiting}. We use the JEPA loss $\mathcal L_{\mathrm{JEPA}}$~\cite{bardes2024revisiting} to align $\hat{\bm Z}^{f}$ with $\bm Z^{f}$, making the ego-action prediction align with the real crash evolution.

To make ego-action prediction for downstream planning, a risk decoder $(\mathcal D)$ maps the predicted tokens to a risky ego-action $\bm\tau^{r}$ and obtains the action riskiness scores $s_i$, where $i\in[1, T+H]$ indexes the observed and future frames. A $L_1$ trajectory loss $\mathcal L_{\mathrm{traj}}$ supervises the risky ego-action $\bm\tau^{r}$ against target pseudo-relative actions $\bm a_f$.

Notably, the action risk scores should fit the scene risk evolution. We assign each frame a label $y_i=(0,1,2)$ for normal, precursor, and critical, respectively, and encourage high scores in critical frames through $\mathcal L_{\mathrm{ord}}
=\frac{1}{|\Omega|}
\sum_{(i,j)\in\Omega}\max[0,\, \gamma + s_i - s_j]$, where $\Omega=\{(i,j)\mid y_i<y_j\}$, and $\gamma>0$ is a margin manifesting the score difference.

To suppress high scores from unsupported crash causes, we also pair observed videos with disturbing causes and penalize $\mathcal L_{\mathrm{mis}}
=\frac{1}{T+H}\sum_{i=1}^{T+H}\max(0,s_i)$. Thus, the crash memory initialization is fulfilled by minimizing:
\begin{equation}
\mathcal L_{\mathrm{CMVP}}=\mathcal L_{\mathrm{JEPA}}+\lambda_{\mathrm{traj}}\mathcal L_{\mathrm{traj}}+\lambda_{\mathrm{ord}}\mathcal L_{\mathrm{ord}}+\lambda_{\mathrm{mis}}\mathcal L_{\mathrm{mis}},
\label{eq:cmvp_loss}
\end{equation}
where the \(\lambda\) terms balance the losses. The CMVP weight is then frozen for subsequent planner optimization.

\subsection{Crash Causality Elicited Planner Optimization}
\label{sec:planning}

The crash causality learned in CMVP enables the planner to imagine the most extreme crashes rarely encountered in normal driving. Yet, transferring this real crash knowledge to planning still requires adapting both the hazardous behavior and its prevention to the current interaction. We therefore use the retrieved crash memory entry to elicit risky actions, and use its preventive advice to supervise safe responses.

\vspace{0.25em}
\noindent\textbf{Risky-Action Causality Grounding.}
To associate crash knowledge with the current scene $\bm O_t$ and ego state $\bm u_t$, we leverage Qwen3VL-8B~\cite{yang2025qwen3} to parse $\bm O_t$ and query its crash memory entry $m_k$ from $\mathcal M_v$. To check the compatibility of the retrieved entry with $\bm O_t$, we perform a \emph{risk scene occurrence check} with $(c_k,d_k)$ in $m_k$, yielding a grounding indicator $g_t\in\{0,1\}$ for entry compatibility checking. For a compatible memory entry, the pretrained CMVP combines $(c_k,d_k)$ with $\bm O_t$ and ego state $\bm u_t$, allowing the Risk-JEPA predictor to imagine risk tokens that the grounded cause matches in the current scene. As planning proceeds, the grounding verdicts $g_t$ are accumulated per entry and aggregated at each reflection round to guide memory revision.

\vspace{0.25em}
\noindent\textbf{Risky-Action Injection.}
As mentioned, the Risk-JEPA predictor $\mathcal P_\psi$ produces future risk tokens $\bm Z_t^{r}$ from the grounded crash cause and scene context $(c_k,d_k)$, current observations $\bm O_t$, and ego state $\bm u_t$ at time $t$. Notably, a grounded entry may still predict little risk growth in the current scene, so its imagined evolution needs further assessment before injection. The risk decoder $\mathcal D$ scores $\bm Z_t^{r}$ to obtain per-step scores $s_{t,i}$, quantifying how the predicted risk evolves with time. Based on these scores, the \emph{action risk gate} admits the future peak score exceeding the observed mean by a margin:
\begin{equation}
b_t=\mathbb I(\max_{H<i\le T+H}s_{t,i}>\bar s_t+\delta_v),
\label{eq:risk_activation}
\end{equation}
where $\bar s_t=\frac{1}{T}\sum_{i=1}^{T}s_{t,i}$ is the mean riskiness score for future $T$ frames and $b_t=0$ for ungrounded entries. Since memory entry revisions can change the predicted risk evolution, $\delta_v$ is re-calibrated in reflection round $v$ to a fixed high quantile in the querying sequence of training, which keeps risky action injection selective as memory evolves.

The risk gate controls risk injection into a shared $L$-block DiT planner~\cite{xiong2026recogdrive}. To keep the input dimension unchanged between direct and preventive planning, we reserve learned null tokens $\bm Z^\varnothing$ for the risk tokens. When $b_t=0$, the planner operates directly on scene tokens $\bm S_t$ extracted by V-JEPA~2 from $\bm O_t$. When $b_t$=$1$, a linear projection of $\bm Z_t^{r}$ replaces learned null tokens $\bm Z^\varnothing$, forming gated risk tokens:
\begin{equation}
\bm Z_t^{\mathrm{gate}}
=(1-b_t)\bm Z^{\varnothing}
+b_t\,\mathrm{Proj}(\bm Z_t^{\mathrm r}).
\label{eq:risk_gate_tokens}
\end{equation}
To enable end-to-end planner optimization, we concatenate $\bm Z_t^{\mathrm{gate}}$ and $\bm S_t$ and feed them to the DiT planner.

\noindent\textbf{Prevention-Guided Action Supervision.}
To teach the planner how to avoid the imagined crash situation, we first decode $\bm Z_t^{r}$ into a pseudo-relative trajectory using the CMVP risk decoder $\mathcal D$. Because CMVP is trained on normalized displacements, we align its sampling interval with the measured ego-motion history and rescale the decoded displacements by a factor of $H$, recovering $\bm\tau_t^{r}$ as a counterfactual risk reference. We then use Qwen3-VL-8B to combine the final position and heading of $\bm\tau_t^{r}$, preventive advice $p_k$ in $m_k$, and ego state $\bm u_t$. It outputs a preventive policy that specifies a longitudinal action and a bounded timing ratio, which guides bounded timing adjustments to the expert trajectory $\bm\tau_t^{n}$ and nearby ego-trajectory candidates. 

Among candidates, we select the one with the greatest gap from $\bm\tau_t^{r}$ as the safe target $\bm\tau_t^{s}$. This forms the counterfactual triplet $\mathcal T_t=(\bm\tau_t^{n},\bm\tau_t^{r},\bm\tau_t^{s})$, linking normal motion, imagined risk, and prevention within the same scene. Both direct and risk-injected planning use the same \textbf{diffusion loss}~\cite{ho2020denoising}, with targets $\bm\tau_t^{n}$ and $\bm\tau_t^{s}$, respectively.

\vspace{0.25em}
\noindent\textbf{Trajectory Verification in Training.}
To avoid supervising the planner with infeasible trajectories, the verifier checks road and ego-motion constraints and consistency for candidate prevention trajectories. The accepted trajectories are retained as supervision targets $\bm\tau_t^{s}$, while rejected ones are maintained for further search under the same policy.

\subsection{Abductive Crash Memory Entry Revision}
\label{sec:ara}

A failed preventive trajectory may imply an incompatible crash cause for risky actions. 
We use accumulated planning feedback $\mathcal F_{v,k}$ to infer which part of $m_k$ requires revision, aligning risky action injection with real crash causality. 

\vspace{0.25em}
\noindent\textbf{Planning Feedback and Entry Support Checking.}
At the reflection round $v$, we fix $\mathcal M_v$, the trained planner $f_\theta$, and collected feedback $\mathcal F_{v,k}$. Each scene $\{\bm O_t,\bm u_t\}$ records the grounding verdict $g_t$ and riskiness score $b_t$. For $b_t=1$, we generate direct and risky action injected plans $\hat{\bm\tau}_t^0$ and $\hat{\bm\tau}_t^r$ using $\{\bm O_t,\bm u_t\}$. For the preventive policy, we define an acceptance value $\alpha_t\in\{0,1\}$ for $\hat{\bm\tau}_t^r$ and its gain $\eta_t=q(\hat{\bm\tau}_t^r)-q(\hat{\bm\tau}_t^0)$ measuring planning quality improvement.

For the $k^{th}$ entry $m_k$ in the reflection round $v$, the feedback $\mathcal F_{v,k}$ summarizes its degree of support over retrieved queries, acceptance values, and planning gains over gated queries as $\bar g_{v,k}$, $\bar\alpha_{v,k}$, and $\bar\eta_{v,k}$ within one reflection round. It also retains the scene context and ego-trajectory verifier records. Comparing these means with fixed thresholds gives a binary check indicator $\bm\chi_{v,k}\in\{0,1\}^3$ whose three bits flag causality grounding, response feasibility, and prevention effectiveness, respectively. $m_k$ requires at least $n_{\min}$ applicable records. $m_k$ failing at least one supporting check is collected in the entry revision set $\Delta_v^-\leftarrow\{m_k:\min(\bm\chi_{v,k})=0\}$ for abductive revision.

\vspace{0.25em}
\noindent\textbf{Abductive Prevention Advice Revision.}
For each $m_k\in\Delta_v^-$, $\mathcal A_{\mathrm{abd}}(m_k,\mathcal F_{v,k})$ infers the most plausible explanation of the failed checks from the supporting records and source crashes, then revises only the implicated component to obtain $m'_k$ (Eq.~\ref{eq:rc_reflection}). Fig.~\ref{fig:method} shows a rejected defensive plan even though the grounding and risk checks pass, \emph{i.e.}, that a grounded cause ``\emph{cut-in}'' activates the risk gate, but the preventive plan is rejected. Abduction attributes this to a ``\emph{cut-in closer than imagined}'' and revises the advice from ``\emph{brake 2s ahead}'' to ``\emph{brake 4s ahead}''. The accepted revisions replace their original entries to form $\mathcal M_{v+1}$. The updated $(c_k,d_k)$ guide risk imagination, while the updated $p_k$ guides preventive supervision. We regenerate the affected training triplets $\mathcal T_t$ for the next round, whose feedback further evaluates the revisions in training.

\subsection{Test-Time Planner Evolution}
\label{sec:reflection}

In inference, \modelname~generalizes unseen scenes without access to the quality function $q(.)$ of the prevention policy. Instead, policy checks evaluate generated plans using observed scene clues, and crash memory entries associated with repeatedly rejected plans undergo abductive revision.

The advice $p_k$ in a memory entry defines the preventive policy under which candidate plans are used, so a plan that the verifier accepts is exactly the safe target $\bm\tau_t$ implied by the entry's latest advice. With no expert trajectory at test time, this is the only available safety supervision. Specifically, we introduce a zero-initialized residual adapter $\mathcal R_\omega$, parameterized by $\omega$, to refine the risk representation $\bm Z_t^{r}$ before concatenating with the scene tokens $\bm S_t$ when $b_t=1$. The adapter is updated by minimizing:
\begin{equation}
\mathcal L_{\mathrm{tta}}(\omega)
=\rho\!\left(
\hat{\bm\tau}_t^1(\omega),
\bm\tau_t
\right),
\label{eq:tta}
\end{equation}
where $\mathcal L_{\mathrm{tta}}$ is the test-time adaptation objective, $\omega$ denotes the parameters of the residual adapter $\mathcal R_\omega$, and $\hat{\bm\tau}_t^1(\omega)$ is the risk-injected plan generated with the adapter-refined risk token representation. The verifier-accepted trajectory $\bm\tau_t$ is treated as a fixed supervision target, and $\rho$ denotes the smooth $L_1$ loss. Only $\omega$ is optimized during this update.

\section{Experiments}

\subsection{Evaluation Settings}
We train \modelname~on the NAVSIM \texttt{navtrain} split and evaluate it on the NAVSIM-v2 \texttt{navtest} split and the two-stage NAVSIM \texttt{hard} split~\cite{DBLP:conf/nips/DaunerHLWHY0GI024}. \texttt{navtest} uses a one-stage protocol of 12,146 scenarios, whereas \texttt{navhard} combines 450 original observations in Stage~1 with 5,462 pre-generated observations in Stage~2 and reports EPDMS across the two stages. \modelname~is also tested on the closed-loop HUGSIM benchmark~\cite{zhou2025hugsim} over all 436 scenarios in zero-shot mode, which are graded into \emph{easy}, \emph{medium}, \emph{hard} and \emph{extreme} difficulty levels. Our comparisons cover conventional end-to-end planners, vision-language action (VLA) models, and world action models (WAMs).
\begin{table}[t]\scriptsize
    \centering
     \caption{Comparison on NAVSIM-v2 \texttt{navtest}. EPDMS reports the
    highest available score for each listed configuration. \textbf{Bold}-the best, \underline{underlined}-the second-best.
    C denotes camera input, $n$C specifies the number of views, and L denotes LiDAR.} 
    \vspace{-1em}
    \label{tab:navsim_v2_comparison}
    \begingroup
    \setlength{\tabcolsep}{1.5pt}
    \renewcommand{\arraystretch}{1.03}
    \resizebox{\columnwidth}{!}{%
    \begin{tabular}{@{}l|c|rrrrrrc@{}}
        \toprule
        Method & Sensors & NC$\uparrow$ & DAC$\uparrow$ & EP$\uparrow$ & TTC$\uparrow$ & HC$\uparrow$ & EC$\uparrow$ & \textbf{EPDMS}$\uparrow$ \\
        \hline
        \rowcolor{gray!15}
        \multicolumn{9}{c}{\textit{End-to-End Methods}} \\
              Hydra-MDP++~\cite{li2025hydra} & 3C & 98.8 & 97.8 & 84.0 & 95.3 & -- & \textbf{96.8} & 84.1 \\
        DriveSuprim~\cite{yao2026drivesuprim} & 3C & 97.8 & 97.9 & \underline{90.6} & 97.1 & \underline{98.3} & 77.9 & 86.0 \\
        SparseDriveV2~\cite{sun2026sparsedrivev2} & 3C & 98.1 & 98.1 & \textbf{91.1} & 97.3 & 98.2 & 78.4 & 90.1 \\
        ARTEMIS~\cite{feng2025artemis} & 3C+L & 98.3 & 95.1 & 81.5 & 97.4 & \underline{98.3} & -- & 83.1 \\
        DiffusionDrive~\cite{DBLP:conf/cvpr/LiaoCY0WYZLZZW25} & 3C+L & 98.2 & 95.9 & 87.5 & 97.3 & \underline{98.3} & 87.7 & 84.5 \\
        DiffusionDriveV2~\cite{zou2025diffusiondrivev2} & 3C+L & 97.7 & 96.6 & 88.9 & 97.2 & 97.8 & \underline{91.0} & 87.5 \\
        
        \hline
        \rowcolor{gray!15}
        \multicolumn{9}{c}{\textit{VLA Methods}} \\
        ReCogDrive~\cite{xiong2026recogdrive} & 1C & 98.3 & 95.2 & 87.1 & 97.5 & \underline{98.3} & 86.5 & 83.6 \\
          ELF-VLA-8B~\cite{DBLP:conf/cvpr/LuoLCXLSYW26}& 1C & 98.9& 98.1 & 88.5 & 98.4 & \underline{98.3} &87.2  & 87.1\\
AutoDrive-$R^{2}$-7B~ \cite{yuan2026autodrive}& 1C & 95.3& 81.0  & 84.7& 93.9 &98.2&83.3 &70.6\\
        
        Reflect-VLA-2B~\cite{luo2026reflect}& 1C & 98.9& 97.0 & 88.1 & 98.4 & \textbf{98.4} &86.8  & 89.5\\

        WAM-Flow~\cite{xu2026wam} & 1C & 98.5 & 94.5 & 86.9 & 96.8 & 97.6 & 73.9 & 84.7 \\
        WAM-Diff~\cite{xu2025wam} & 1C & 99.0 & 98.4 & 87.0 & 98.6 & 98.1 & 78.5 & 89.7 \\
        \hline
        \rowcolor{gray!15}
        \multicolumn{9}{c}{\textit{World-Action and World-Model Methods}} \\
    SafeDrive~\cite{DBLP:conf/cvpr/KimOYSKC26} & 3C+L & \textbf{99.5} &\underline{99.0} &88.6&\textbf{98.9}&98.2  &81.9 &87.5 \\

                     Latent-WAM~\cite{wang2026latent} & 3C & 98.1 & 97.3 & 87.7 & 97.3 & 98.1 & 87.3 & 89.3 \\

        WA-JEPA~\cite{wang2026wa} & 4C & \underline{99.4} & 98.2 & 87.8 & \textbf{98.9} & \underline{98.3} & 88.1 & \textbf{91.7} \\
        DriveFuture~\cite{hong2026drivefuture} & 6C & 98.8 & \textbf{99.1} & 86.6 & 98.4 & \underline{98.3} & 74.8 & 89.9 \\
         DriveWorld-VLA~\cite{liu2026driveworld} & 3C & 98.6 & \textbf{99.1} & 87.4 & 97.9 & 97.8 & 78.6 & 86.8 \\
    
        \hline
        Drive-JEPA~\cite{wang2026drive} & 1C & 98.4 & 98.6 & 88.4 & 97.8 & 97.9 & 84.8 & 87.8 \\
         DreamerAD~\cite{yang2026dreamerad} & 1C & 98.0 & 97.2 & 87.8 & 97.4 & \underline{98.3} & 72.4 & 87.7 \\
                Discrete-WAM~\cite{yao2026discrete} & 1C & 98.5 & 98.2 & 90.5 & 97.9 & \underline{98.3} & 78.1 & 90.4 \\
          DriveVLA-W0~\cite{li2026drivevla} & 1C & 98.5 & \textbf{99.1} & 86.4 & 98.1 & 97.9 & 58.9 & 86.1 \\
        CoWorld-VLA~\cite{huang2026coworld} & 1C & 99.1 & 97.0 & 87.9 & 98.5 & 98.2 & 86.2 & 90.0 \\
        \hline
        \modelname & 1C &99.1 & 98.7 & 88.3 & \underline{98.8} & \underline{98.3} & 78.7 & \underline{90.8} \\
        \bottomrule
    \end{tabular}%
    }
    \endgroup
    \vspace{-1.5em}
\end{table}

\subsection{Implementation Details} 
\faCaretRight\textbf{Training Recipe}: For CMVP, we refine the original cause annotations in MM-AU~\cite{DBLP:journals/pami/LiFXYLXLC26} using Qwen3VL-32B~\cite{yang2025qwen3} with a custom prompt template and human verification. We adapt V-JEPA~2 ViT-L with rank-8 LoRA. Each clip contains 16 observation frames and 16 future frames sampled every 0.5s at a resolution of $192\times320$. We train CMVP for 100 epochs with a batch size of 16 per GPU and a learning rate of $10^{-4}$. We use Muon~\cite{jordan2024muon} for trainable matrix weights in V-JEPA~2 ViT-L and AdamW~\cite{loshchilov2017fixing} for biases and normalization parameters. The EMA decay increases from 0.996 to 1.0. In Eq.~\ref{eq:cmvp_loss}, we set $\lambda_{\mathrm{traj}}{=}1.0$, $\lambda_{\mathrm{ord}}{=}\lambda_{\mathrm{mis}}{=}0.1$, and $\gamma{=}0.2$. 

With frozen CMVP, we train a 16-layer DiT planner~\cite{xiong2026recogdrive} for 50 reflection rounds, reviewing the crash memory between rounds and recalibrating the risk-gate threshold $\delta_v$ in each round to the $95^{th}$ percentile of predicted risk increases during training, and 
we set $n_{\min}=12$ with cross-round feedback accumulation.
We train the planner with a batch size of 32 and a cosine learning-rate schedule, and we employ both Muon and AdamW optimizers, setting the AdamW base learning rate to $5\times10^{-5}$ and the Muon base rate to $5\times10^{-6}$. We use 100 DiT diffusion timesteps for planner training and 5 denoising steps at inference. 

All experiments are run on 8 NVIDIA RTX PRO 5000 GPUs with 72 GB RAM, and we measure inference latency on a single NVIDIA GeForce RTX 4090. For fair comparison, all methods avoid candidate trajectory scoring.
\begin{table}[t]\scriptsize
    \centering
    \caption{Comparisons under two-stage (S1\&S2) NAVSIM \texttt{hard}
    evaluations. \textbf{Bold}-the best, \underline{underlined}-the second-best. Metrics are ranked separately, and EPDMS is reported across S1 and S2.}
    \vspace{-1em}
    \label{navsim hard}
    \begingroup
    \setlength{\tabcolsep}{1.5pt}
    \renewcommand{\arraystretch}{1.08}
    \resizebox{\columnwidth}{!}{%
    \begin{tabular}{@{}l|c|c|rrrrrrrc@{}}
        \toprule
        Method & Sensors & Stage
        & NC$\uparrow$ & DAC$\uparrow$ & EP$\uparrow$ & TTC$\uparrow$ & HC$\uparrow$ & EC$\uparrow$
        & S.$\uparrow$ & \textbf{EPDMS}$\uparrow$ \\
        \hline
        \rowcolor{gray!15}
        \multicolumn{11}{c}{\textit{Traditional E2E policies}} \\
        \multirow{2}{*}{GuideFlow~\cite{liu2026guideflow}} & \multirow{2}{*}{3C} & S1 & 96.6 & 80.5 & 82.3 & 94.9 & \underline{97.7} & 67.8 & -- & \multirow{2}{*}{27.1} \\
        & & S2 & \underline{87.3} & 76.7 & 84.3 & \textbf{85.1} & 93.1 & 44.5 & -- & \\
        \hline
        \rowcolor{gray!15}
        \multicolumn{11}{c}{\textit{VLA-based policies}} \\
        \multirow{2}{*}{DriveVLA-W0~\cite{li2026drivevla}} & \multirow{2}{*}{1C} & S1 & 96.8 & 83.3 & 84.6 & 95.3 & 97.6 & 78.2 & -- & \multirow{2}{*}{24.4} \\
        & & S2 & 76.8 & 64.3 & \underline{89.2} & 75.0 & 95.8 & 53.1 & -- & \\
        \cdashline{1-11}
        \multirow{2}{*}{ReCogDrive~\cite{xiong2026recogdrive}} & \multirow{2}{*}{1C} & S1 & 96.4 & 78.9 & 82.6 & 95.6 & 97.6 & 74.2 & 67.7 & \multirow{2}{*}{25.7} \\
        & & S2 & 80.2 & 65.0 & 85.2 & 76.9 & \underline{96.6} & 71.8 & 37.6 & \\
        \cdashline{1-11}
        \multirow{2}{*}{SGDrive~\cite{Li_2026_CVPR}} & \multirow{2}{*}{1C} & S1 & 95.8 & 87.6 & 84.4 & 94.7 & \textbf{97.8} & 28.9 & 71.1 & \multirow{2}{*}{25.5} \\
        & & S2 & 79.4 & 65.4 & 88.9 & 75.3 & 96.4 & 29.6 & 35.2 & \\
        \cdashline{1-11}
        \multirow{2}{*}{CoWorld-VLA~\cite{huang2026coworld}} & \multirow{2}{*}{1C} & S1 & \underline{98.0} & 89.6 & 84.6 & 96.9 & 97.6 & 78.2 & 79.5 & \multirow{2}{*}{31.3} \\
        & & S2 & 80.1 & 72.4 & 87.7 & 73.4 & 95.6 & 71.7 & 38.9 & \\
        \cdashline{1-11}
        \multirow{2}{*}{DynVLA~\cite{pmlr-v306-shang26f}} & \multirow{2}{*}{1C} & S1 & 95.8 & 86.0 & 84.4 & 94.0 & 97.6 & 72.4 & 73.4 & \multirow{2}{*}{30.4} \\
        & & S2 & 80.5 & 73.1 & 88.0 & 76.4 & 96.4 & 60.0 & 41.4 & \\
        \cdashline{1-11}
        \multirow{2}{*}{DriveVA~\cite{liu2026driveva}} & \multirow{2}{*}{1C} & S1 & 96.9 & 91.8 & 82.5 & 95.6 & 97.6 & 51.1 & 76.4 & \multirow{2}{*}{31.9} \\
        & & S2 & 83.4 & 75.9 & 84.0 & 79.4 & 96.3 & 31.9 & 41.9 & \\
        \hline
        \rowcolor{gray!15}
        \multicolumn{11}{c}{\textit{WAM-based policies}} \\
        \multirow{2}{*}{Latent-WAM~\cite{wang2026latent}} & \multirow{2}{*}{3C} & S1 & 96.9 & 89.1 & 83.9 & 94.7 & 97.6 & 78.7 & 77.4 & \multirow{2}{*}{34.4} \\
        & & S2 & 80.4 & 75.0 & 86.6 & 77.3 & 96.1 & 72.7 & 43.7 & \\
        \cdashline{1-11}
        \multirow{2}{*}{WA-JEPA~\cite{wang2026wa} } & \multirow{2}{*}{4C} & S1 & \textbf{98.4} & 91.5 & 82.9 & \textbf{97.7} & \textbf{97.8} & \textbf{81.3} & 81.9 & \multirow{2}{*}{37.7} \\
        & & S2 & 86.5 & 77.2 & 83.7 & 82.5 & 96.4 & 67.4 & \textbf{47.0} & \\
        \cdashline{1-11}
        \multirow{2}{*}{EponaV2~\cite{xu2026eponav2}} & \multirow{2}{*}{1C} & S1 & 97.3 & 90.7 & 83.3 & \underline{97.3} & 97.6 & 60.9 & -- & \multirow{2}{*}{36.1} \\
        & & S2 & 83.6 & 78.0 & 86.0 & 80.3 & 96.1 & 52.0 & -- & \\
        \cdashline{1-11}
        \multirow{2}{*}{Metis~\cite{li2026metis}} & \multirow{2}{*}{1C} & S1 & 96.6 & 87.8 & 84.5 & 95.6 & \textbf{97.8} & 77.8 & 75.8 & \multirow{2}{*}{32.2} \\
        & & S2 & 79.6 & 73.3 & 85.8 & 76.6 & 95.4 & \textbf{75.3} & 41.7 & \\
        \cdashline{1-11}
        \multirow{2}{*}{DriveFine~\cite{dang2026drivefine}} & \multirow{2}{*}{1C} & S1 & 97.6 & 90.0 & 84.9 & 96.7 & 97.6 & 72.0 & 74.4 & \multirow{2}{*}{30.5} \\
        & & S2 & 82.1 & 71.3 & 88.1 & 74.3 & \textbf{96.8} & 72.8 & 41.0 & \\
        \cdashline{1-11}
        \multirow{2}{*}{DriveLaW~\cite{xia2026drivelaw}} & \multirow{2}{*}{1C} & S1 & 97.3 & 89.1 & 84.3 & 97.1 & \textbf{97.8} & 67.6 & -- & \multirow{2}{*}{30.6} \\
        & & S2 & 82.5 & 67.6 & 84.8 & 78.5 & 96.4 & 57.3 & -- & \\
        \cdashline{1-11}
        \multirow{2}{*}{DriveWAM~\cite{shi2026drivewam}} & \multirow{2}{*}{1C} & S1 & 97.2 & 92.7 & 84.6 & 95.8 & \textbf{97.8} & \textbf{81.3} & 81.7 & \multirow{2}{*}{36.2} \\
        & & S2 & 82.2 & 76.4 & 87.0 & 77.5 & 95.2 & \underline{73.0} & 45.3 & \\
        \cdashline{1-11}
        \multirow{2}{*}{SUV~\cite{yuan2026suv}} & \multirow{2}{*}{1C} & S1 & 96.9 & 94.2 & 84.1 & 95.6 & \textbf{97.8} & \underline{79.6} & \underline{82.3} & \multirow{2}{*}{36.9} \\
        & & S2 & 82.7 & 74.2 & 86.0 & 78.9 & 95.9 & 69.1 & 43.9 & \\
      \cdashline{1-11}
        \multirow{2}{*}{Drive-JEPA~\cite{wang2026drive}} & \multirow{2}{*}{1C} & S1 & 95.3 & \textbf{96.4} & 85.1 & 94.9 & 97.3 & 35.1 & -- & \multirow{2}{*}{37.7} \\
        & & S2 & \textbf{87.8} & \textbf{86.0} & 80.2 & \underline{84.7} & 93.0 & 27.2 & -- & \\
        \cdashline{1-11}
        \multirow{2}{*}{BeyondDrive(NegWAM)~\cite{zhang2026reinforcing}} & \multirow{2}{*}{1C} & S1 & 96.6 & 93.1 & \textbf{96.9} & 95.8 & \textbf{97.8} & 78.7 & - & \multirow{2}{*}{\underline{38.8}} \\
        & & S2 & 81.2 & 77.7 & \textbf{97.0} & 77.7 & 95.4 & 72.2 & - & \\
        \cdashline{1-11}
        \multirow{2}{*}{\modelname} & \multirow{2}{*}{1C} & S1 & 97.3 & \underline{95.8} & \underline{85.2} & 96.0 & \textbf{97.8} & 69.3 & \textbf{83.0} & \multirow{2}{*}{\textbf{39.1}} \\
        & & S2 & 84.1 & \underline{78.5} & 87.3 & 81.0 & 96.5 & 60.8 & \underline{46.9} & \\
        \bottomrule
    \end{tabular}%
    }
    \endgroup
    \vspace{-1em}
\end{table}

\begin{table}[t]
    \centering
    \caption{Leaderboards on HUGSIM (all 436 scenarios). $n$C-- the number of views. \textbf{Bold}-- the best for 1C configuration.}
    \vspace{-1em}
    \label{hugsim}
    \scriptsize
    \setlength{\tabcolsep}{2pt}
\renewcommand{\arraystretch}{1.08}
    \resizebox{\columnwidth}{!}{%
    \begin{tabular}{@{}lcccccccc@{}}
        \toprule
        Method & Sensors & NC & DAC & TTC & Comf. & PDMS & RC & HD-Score \\
        \midrule        
        Latent-WAM~\cite{wang2026latent} & 3C & 0.434 & 0.942 & 0.368 & 0.968 & 0.360 & 0.394 & 0.244 \\
        BeyondDrive(LTFv7)~\cite{wang2026beyond} & 3C & -- & -- & -- & -- & -- & 0.462 & 0.348 \\
        WA-JEPA~\cite{wang2026wa} & 4C & 0.686 & 0.964 & 0.612 & 0.662 & 0.572 & 0.569 & 0.446 \\
        DrivoR~\cite{kirby2026driving} & 4C & 0.522 & 0.956 & 0.462 & 0.939 & 0.448 & 0.472 & 0.325 \\
        UniAD~\cite{hu2023planning} & 6C & 0.656 & 0.932 & 0.516 & 0.663 & 0.494 & 0.438 & 0.312 \\
        VAD~\cite{jiang2023vad} & 6C & 0.412 & 0.903 & 0.280 & 0.953 & 0.283 & 0.301 & 0.139 \\     
        \hline
          DriveWAM~\cite{shi2026drivewam} & 1C & 0.419 & 0.956 & 0.366 & 0.944 & 0.358 & 0.440 & 0.278 \\
          AutoDrive-$R^{2}$-7B~\cite{yuan2026autodrive}& 1C & 0.359 & 0.847 & 0.299 & 0.943 & 0.271 & 0.323& 0.149 \\
          DriveVLA-W0~\cite{li2026drivevla}& 1C & 0.562 & 0.936 & 0.483& \textbf{0.969} & 0.473 & 0.457& 0.331 \\
        Drive-JEPA~\cite{wang2026drive} & 1C& \textbf{0.739} & \textbf{0.965} & \textbf{0.686} & 0.852 & \textbf{0.653} & 0.432 & 0.338 \\
        \modelname~w/o TTA & 1C & 0.717 & 0.955 & 0.648 & 0.573 & 0.555 & 0.564 & 0.415 \\
        \modelname~w/o CMVP & 1C & 0.712 & 0.954 & 0.639 & 0.578 & 0.549 & 0.553 & 0.405 \\
                \modelname & 1C & 0.717 & 0.955 & 0.648 & 0.572 & 0.555 & \textbf{0.566} & \textbf{0.417} \\
        \midrule
    \end{tabular}%
    }\par\nointerlineskip
    \resizebox{\columnwidth}{!}{%
  
    \begin{tabular}{@{}lccccc@{}}
        \rowcolor{black!10}
        \multicolumn{6}{c}{HD-Score ($\uparrow$) by Difficulty Level} \\
        Method & Sensors
    & \begin{tabular}[c]{@{}c@{}} Easy\\($n{=}80$)\end{tabular}
    & \begin{tabular}[c]{@{}c@{}} Medium\\($n{=}157$)\end{tabular}
    & \begin{tabular}[c]{@{}c@{}} Hard\\($n{=}96$)\end{tabular}
    & \begin{tabular}[c]{@{}c@{}} Extreme\\($n{=}103$)\end{tabular} \\
\hline
        Latent-WAM~\cite{wang2026latent} & 3C & 0.745 & 0.141 & 0.128 & 0.118 \\
        WA-JEPA~\cite{wang2026wa} & 4C & 0.798 & 0.556 & 0.306 & 0.136 \\
        DrivoR~\cite{kirby2026driving} & 4C & 0.780 & 0.291 & 0.200 & 0.141 \\
        UniAD~\cite{hu2023planning}  & 6C & 0.640 & 0.372 & 0.210 & 0.063 \\
        VAD~\cite{jiang2023vad}  & 6C & 0.420 & 0.085 & 0.077 & 0.063 \\
       \hline
    DriveWAM~\cite{shi2026drivewam} & 1C& \textbf{0.822} & 0.160 & 0.172 & \textbf{0.134} \\
        Drive-JEPA~\cite{wang2026drive} & 1C & 0.649 & 0.423 & 0.199 & 0.098 \\
      NegWAM~\cite{zhang2026reinforcing} & 1C & 0.817 & 0.158 & 0.142 & 0.108 \\
         
         AutoDrive-$R^{2}$-7B~\cite{yuan2026autodrive}& 1C & 0.414 & 0.086 & 0.062& 0.121 \\
         
         DriveVLA-W0~\cite{li2026drivevla}& 1C & 0.699 & 0.360&0.194 &0.130  \\
        \modelname~w/o TTA & 1C & 0.680 & \textbf{0.567} & 0.262 & 0.103 \\
        \modelname~w/o CMVP & 1C & 0.683 & 0.549 & 0.249 & 0.101 \\
        \modelname & 1C & 0.680 & \textbf{0.567} & \textbf{0.272} & 0.103 \\
        \bottomrule
    \end{tabular}%
    }
\vspace{-1em}
\end{table}
\subsection{Main Results}
\begin{figure*}[!t]
  \centering
  \includegraphics[width=\linewidth]{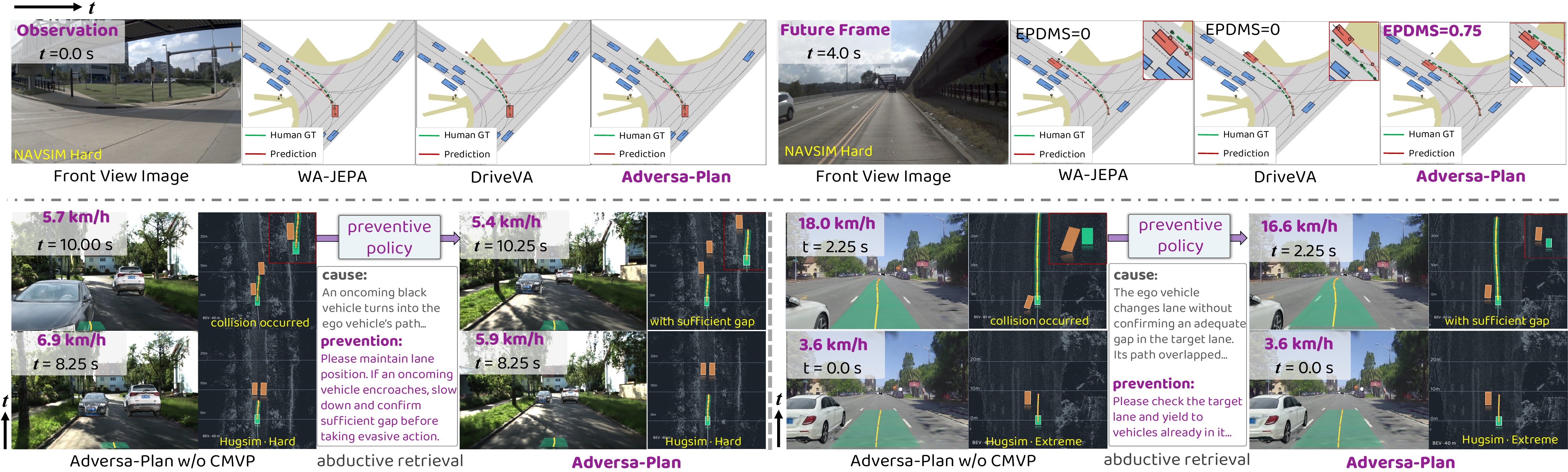}
    \vspace{-1em}
\caption{Qualitative visualizations of planning performance on one NAVSIM \texttt{hard} example by WA-JEPA~\cite{wang2026wa}, DriveVA~\cite{liu2026driveva}, \modelname~w/o CMVP, and \modelname~(top), and the causal-interpretation of \modelname~on some examples in HUGSIM.}
 \label{fig:5-1}
 \vspace{-0.9em}
\end{figure*}

\faCaretRight\textbf{NAVSIM-v2 Evaluation (\texttt{navtest} and \texttt{hard}).}
As shown in Tab.~\ref{tab:navsim_v2_comparison}, \modelname~achieves the highest EPDMS among single-camera (1C) planners on NAVSIM-v2 \texttt{navtest}. Although \modelname~does not outperform multi-camera methods (e.g., WA-JEPA), it achieves the best overall performance on the more difficult NAVSIM \texttt{hard} benchmark (Tab~\ref{navsim hard}). This result aligns with our training design, which grounds risk imagination in real crash causality and pairs imagined risks with preventive responses.\\ 
\faCaretRight\textbf{Unseen Driving Scenario Evaluation.}
To evaluate \modelname~on unseen driving scenario generalization, we directly transfer it to HUGSIM with zero-shot closed-loop evaluation. As shown in Tab.~\ref{hugsim}, \modelname~has the highest HD-Score compared with other 1C SOTA methods and remains competitive across different scenario difficulty levels. Notably, its risk-aware adaptability becomes clearer as scenario difficulty increases. Nevertheless, multi-camera methods, \emph{e.g.}, WA-JEPA~\cite{wang2026wa} and DrivoR~\cite{kirby2026driving}, retain as top in extreme scenarios, potentially due to hazards beyond the front camera's field of view, such as ``\emph{rear-adjacent cars}''.  \\
\faCaretRight\textbf{Qualitative Comparison.}
Based on Tab.~\ref{navsim hard}, we select two strong baselines from the VLA and WAM categories (DriveVA and WA-JEPA, respectively) for qualitative comparison in Fig.~\ref{fig:5-1}. On NAVSIM \texttt{hard}, both baselines enter the conflict region, whereas \modelname~maintains a safe margin through preventive planning. On HUGSIM, the ``\modelname~w/o CMVP'' collides with an ``\emph{oncoming vehicle}'' or during an ``\emph{unsafe lane change}''. In contrast, the full \modelname~leverages retrieved crash causes and preventive advice to adjust ego speed, avoiding these collisions. These cases illustrate how real-crash causality grounding translates into preventive driving decisions.\\
\vspace{-1em}
\begin{table}[t]
    \scriptsize
    \centering
    \caption{Full-model results for reflective self-driving models. NAVSIM \texttt{hard} reports one EPDMS across stages
    S1 and S2. HUGSIM results cover all 436 scenarios.}
    \vspace{-1em}
    \label{tab:reflection_comparison}
    \begingroup
    \setlength{\tabcolsep}{1.5pt}
    \renewcommand{\arraystretch}{1.05}
    
    \resizebox{\columnwidth}{!}{%
    \begin{tabular}{@{}l|c|rrrrrrc@{}}
        \toprule
        \rowcolor{gray!15}
        \multicolumn{9}{c}{\textit{NAVSIM-v2}} \\
        Method & Sensors & NC$\uparrow$ & DAC$\uparrow$ 
        & EP$\uparrow$ & TTC$\uparrow$ & HC$\uparrow$ 
        & EC$\uparrow$ & \textbf{EPDMS}$\uparrow$ \\ 
        \hline
        SafeDrive~\cite{DBLP:conf/cvpr/KimOYSKC26} & 3C+L & 99.5 & 99.0 & 88.6 & 98.9 & 98.2 & 81.9 & 87.5 \\

        IRR-Drive-3B~\cite{chen2026irrdrive} & 6C
        & 97.3 & 97.4 & 91.9 & 97.1 & 97.9 & 76.9 & 87.9 \\
        IRR-Drive-4B~\cite{chen2026irrdrive} & 6C
        & 97.0 & 98.3 & 92.3 & 96.8 & 97.6 & 82.2 & 89.0 \\
        
        DriveWorld-VLA~\cite{liu2026driveworld} & 3C & 98.6 & 99.1 & 87.4 & 97.9 & 97.8 & 78.6 & 86.8 \\
        ELF-VLA-8B~\cite{DBLP:conf/cvpr/LuoLCXLSYW26} & 1C & 98.9 & 98.1 & 88.5 & 98.4 & 98.3 & 87.2 & 87.1 \\
        AutoDrive-$R^{2}$-7B~ \cite{yuan2026autodrive}& 1C & 95.3& 81.0  & 84.7& 93.9 &98.2&83.3 &70.6\\
        Reflect-VLA-2B~\cite{luo2026reflect} & 1C & 98.9 & 97.0 & 88.1 & 98.4 & 98.4 & 86.8 & 89.5 \\
        
        \modelname & 1C & 99.1 & 98.7 & 88.3 & 98.8 & 98.3 & 78.7 & \textbf{90.8} \\
        \hline
    \end{tabular}%
    }\par\nointerlineskip

    \resizebox{\columnwidth}{!}{%
    \begin{tabular}{@{}l|c|c|rrrrrrrc@{}}
        \rowcolor{gray!15}
        \multicolumn{11}{c}{\textit{NAVSIM \texttt{hard}}} \\
        Method & Sensors & Stage & NC$\uparrow$ 
        & DAC$\uparrow$ & EP$\uparrow$ & TTC$\uparrow$ 
        & HC$\uparrow$ & EC$\uparrow$ & S.$\uparrow$ 
        & \textbf{EPDMS}$\uparrow$ \\
        \hline
        \multirow{2}{*}{DriveFine~\cite{dang2026drivefine}} 
        & \multirow{2}{*}{1C} & S1 
        & 97.6 & 90.0 & 84.9 & 96.7 & 97.6 & 72.0 & 74.4 
        & \multirow{2}{*}{30.5} \\
        & & S2 & 82.1 & 71.3 & 88.1 & 74.3 & 96.8 & 72.8 & 41.0 & \\
        \multirow{2}{*}{\modelname} 
        & \multirow{2}{*}{1C} & S1 
        & 97.3 & 95.8 & 85.2 & 96.0 & 97.8 & 69.3 & 83.0 
        & \multirow{2}{*}{\textbf{39.1}} \\
        & & S2 & 84.1 & 78.5 & 87.3 & 81.0 & 96.5 & 60.8 & 46.9 & \\
       \hline
    \end{tabular}%
    }\par\nointerlineskip
    \newsavebox{\hugsimOverallBox}
    \sbox{\hugsimOverallBox}{%
    \begin{tabular}{@{}l|c|rrrrrrc@{}}
        \rowcolor{gray!15}
        \multicolumn{9}{c}{\textit{HUGSIM}} \\
        Method & Sensors & NC$\uparrow$ & DAC$\uparrow$
        & TTC$\uparrow$ & Comf.$\uparrow$ & PDMS$\uparrow$
        & RC$\uparrow$ & \textbf{HD-Score}$\uparrow$ \\
        \hline
  AutoDrive-$R^{2}$-7B~\cite{yuan2026autodrive} & 1C
        & 0.359 & 0.847 & 0.299 & 0.943 & 0.271 & 0.323 & 0.149 \\
        \modelname & 1C
        & 0.717 & 0.955 & 0.648 & 0.572
        & 0.555 & 0.566 & \textbf{0.417} \\
        \midrule
    \end{tabular}%
    }

    \resizebox{\columnwidth}{!}{%
        \usebox{\hugsimOverallBox}%
    }\par\nointerlineskip
    \endgroup
    \vspace{-1em}
\end{table}

\begin{table}[!t]\scriptsize
    \centering
            \caption{Ablations for \modelname. TTA: Test-time adapter. Auxiliary CMVP losses ($\mathcal{L}_{\mathrm{ord}}$ \& $\mathcal{L}_{\mathrm{mis}}$) are marked with ``--'' when CMVP is removed. CMVP-\textcolor{darkgreen}{\textbf{s}}: fixed $\mathcal M_0$, CMVP-\textcolor{darkred}{\textbf{r}}: revised $\mathcal M_0$.}
            \vspace{-1em}
    \label{tab:ablation}
    \setlength{\tabcolsep}{4pt}
    \renewcommand{\arraystretch}{1}
    \resizebox{\columnwidth}{!}{
    \begin{tabular}{ccccc|c|ccc}
        \toprule
       \multicolumn{5}{c|}{ablations} & \multicolumn{1}{c|}{NAVSIM v2}
        & \multicolumn{3}{c}{NAVSIM Hard} \\
        \cmidrule(lr){1-5} \cmidrule(lr){6-6}
        \cmidrule(lr){7-9}
       TTA & CMVP-\textcolor{darkgreen}{\textbf{s}}&CMVP-\textcolor{darkred}{\textbf{r}}& $\mathcal{L}_\text{ord}$ & $\mathcal{L}_\text{mis}$ & EPDMS$\uparrow$
        & S1$\uparrow$
        & S2$\uparrow$
        & EPDMS$\uparrow$ \\
        \hline
        \ding{51} &\ding{55} &\ding{51}& \ding{55}&\ding{55} & 88.1
        & 80.7
        & 43.8
        &35.3\\
        \ding{51}& \ding{55}&\ding{51} &\ding{51} &\ding{55} &89.4 
        & 81.3
        & 46.5
        &37.7\\
         \ding{51}     &\ding{55} &\ding{51}&\ding{55} &\ding{51}
        & 90.0
        & 80.7
        & 44.0
        &35.4\\
         \ding{55}& \ding{55}&\ding{51}&\ding{51} &\ding{51}
        & 90.2
        & 82.4
        & 45.4
        & 37.4 \\
       \ding{51} &\ding{55} &\ding{55}&  -- & --
        & 90.5
        & 82.7
        & 44.3
        &36.8  \\ 

 \ding{51}&\ding{51}&\ding{55} & \ding{51}& \ding{51}
        & 90.1
        & 76.2
        & 43.3
        & 33.4 \\
           \ding{51}&\ding{55}&\ding{51} & \ding{51}& \ding{51}
        & \textbf{90.8}
        & \textbf{83.0}
        & \textbf{46.9}
        & \textbf{39.1} \\
        \bottomrule
    \end{tabular}}
\vspace{-1em}
\end{table}
\subsection{Diagnostic Experiments}
\begin{figure}[!t]
  \centering
  \includegraphics[width=\linewidth]{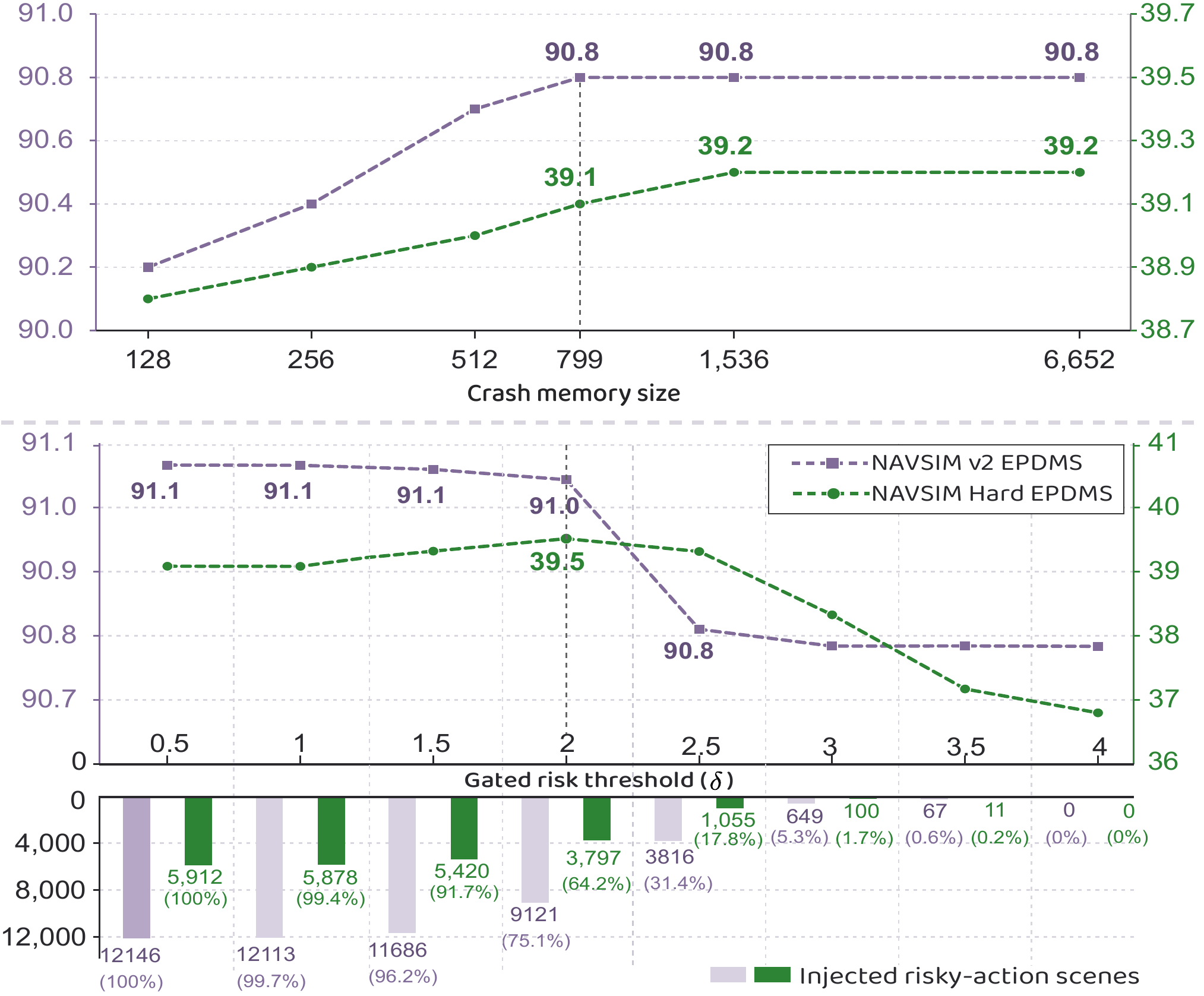}
  \vspace{-1em}
 \caption{Effects of crash-memory size (top) and risk-gate threshold $\delta_v$ on EPDMS, \emph{w.r.t.}, the number of risk-injected scenes.}
 \label{fig4-5}
 \vspace{-1.5em}
\end{figure}
\faCaretRight\textbf{Role of CMVP.}
As shown in Tab.~\ref{hugsim} and Tab.~\ref{tab:ablation}, removing CMVP degrades performance both on NAVSIM-v2, NAVSIM \texttt{hard}, and HUGSIM. By aligning crash memory entries with ego-motion and latent future dynamics, CMVP helps the planner imagine how risks evolve and learn preventive responses through counterfactual supervision.\\
\faCaretRight\textbf{Roles of $\mathcal L_{\mathrm{ord}}$ and $\mathcal L_{\mathrm{mis}}$.}
$\mathcal L_{\mathrm{ord}}$ encourages risk scores to rise from normal to risk, while $\mathcal L_{\mathrm{mis}}$ suppresses scores associated with crash memory entry unsupported by the scene. They enable the risk gate to respond to predicted risk escalation from scene-consistent causes. As shown in Tab.~\ref{tab:ablation}, combining $\mathcal L_{\mathrm{ord}}$ and $\mathcal L_{\mathrm{mis}}$ gets the increased performance. \\
\faCaretRight\textbf{Test-Time Evolution.}
As shown in Tab.~\ref{hugsim} and Tab.~\ref{tab:ablation}, removing the test-time adapter degrades performance on both NAVSIM splits and HUGSIM. This suggests that reusing the verifier-accepted preventive policy as test-time supervision helps the planner adapt to unseen scenes.\\
\faCaretRight\textbf{Crash-Elicited Reflection Superiority.} 
We compare \modelname~with other reflective planners in Tab.~\ref{tab:reflection_comparison}, and it achieves the highest reported overall scores on NAVSIM and HUGSIM. Unlike other reflection methods~\cite{DBLP:conf/cvpr/KimOYSKC26,DBLP:conf/cvpr/LuoLCXLSYW26,luo2026reflect,yuan2026autodrive}, by grounding reflection in real crash causality, \modelname~can trace a failed intervention to its crash memory entry and recall the compatible cause-preventive advice for future planning. This is supported by Tab.~\ref{tab:ablation}, where revising memory between rounds (CMVP-\textcolor{darkred}{\textbf{r}}) yields higher EPDMS than keeping $\mathcal M_0$ fixed (CMVP-\textcolor{darkgreen}{\textbf{s}}), especially more manifest for hard situations. Fig.~\ref{fig:5-1} (bottom) shows how retrieved crash cause guides preventive planning. In the HUGSIM Hard case, ``\emph{an oncoming vehicle encroaches on the ego path}''. Then, 
following the retrieved advice of ``\emph{slow down}'', \modelname~travels at 5.9\,km/h compared with 6.9\,km/h without reflection at $t=8.25$\,s, and also avoids collision in the extreme case.\\
\faCaretRight\textbf{Crash Memory Scaling.} Although we take 4,629 ego-car involved crash videos to aggregate the crash memory entries, we analyze its scaling for performance evaluation. As shown in Fig.~\ref{fig4-5} (top), increasing the crash memory from 128 to 799 entries raises EPDMS on NAVSIM-v2 and NAVSIM \texttt{hard} with manifest benefit. At both 1,536 and 6,652 entries, EPDMS remains at 90.8 on NAVSIM-v2 and increases by only 0.1\% on NAVSIM \texttt{hard}. This saturation may reflect the limited diversity of hazardous behaviors in the available crash videos. Once the memory captures recurring causal chains and their corresponding preventive responses, extra supplied entries may be pattern variations already represented. Still, we aim to elicit risky action imagination, not enumerate all possible risky actions. Therefore, 799 aggregated entries already achieve the best.\\
\begin{table}[t]
    \centering
    \caption{Inference efficiency and performance for egocentric (1C) planners, executed on a single GeForce RTX 4090.}
    \vspace{-1em}
    \label{tab:efficiency}
    \scriptsize
    \setlength{\tabcolsep}{1.0pt}
    \renewcommand{\arraystretch}{1.08}
    \begin{tabular*}{\columnwidth}{@{\extracolsep{\fill}}llcccc@{}}
        \toprule
        Method & VLM & Latency (ms)$\downarrow$
        & Hz$\uparrow$ & PDMS$\uparrow$ & EPDMS$\uparrow$ \\
        \hline
        \rowcolor{black!8}[0pt][0pt]
        \multicolumn{6}{@{}c@{}}{\textit{Without Reflection}} \\
        DriveVLA-W0~\cite{li2026drivevla}
        & Emu3-8B & 690 & 1.45 & 90.2 & 86.1 \\
        SUV (1 step)~\cite{yuan2026suv}
        & -- & 177 & 5.65 & 90.8 & \textbf{91.0} \\
        DriveWAM~\cite{shi2026drivewam}
        & Qwen3VL-8B & 871 & 1.15 & 90.1 & -- \\
        DriveVA~\cite{liu2026driveva}
        & -- & 593 & 1.69 & 90.9 & -- \\
        \modelname
        & -- & \textbf{110} & \textbf{9.09} & \textbf{91.0} & 90.5\\
        \hline
        \rowcolor{black!8}[0pt][0pt]
        \multicolumn{6}{@{}c@{}}{\textit{With Reflection at Risk Scenarios}} \\
        AutoDrive-$R^{2}$-7B~\cite{yuan2026autodrive}
        & Qwen2.5-VL-7B & 12,183 & 0.08 & 89.1 & 70.6\\
        \modelname
        & Qwen3VL-8B & \textbf{2,395} & \textbf{0.42} & \textbf{91.9} & \textbf{90.8} \\
        \bottomrule
    \end{tabular*}
    \vspace{-1em}
\end{table}
\faCaretRight\textbf{Selective Risky-Action Injection.}
While \modelname~adaptively injects risky actions in training, we fix the gate threshold $\delta_v$ to evaluate the effect of injection frequency. As shown in Fig.~\ref{fig4-5} (bottom), higher thresholds reduce risky-action injection frequency. On NAVSIM-v2, expanding injection to nearly all scenes raises EPDMS only from 91.0 to 91.1. Disabling injection ($\delta_v=4$) lowers it to about 90.8. On NAVSIM \texttt{hard}, EPDMS peaks at 39.5 when 64.2\% of scenes receive injection ($\delta_v=2$) and falls slightly with broader injection. The reason is mainly that although the planner can determine the trajectory safety, the best trajectory selection remains uncertain.\\
\faCaretRight\textbf{Inference Efficiency.}
Driving in daily life requires continuous planning, with reflection needed only in
high-risk situations. For direct planning, \modelname~achieves the lowest
end-to-end latency and highest planning frequency among the compared
methods (Tab.~\ref{tab:efficiency}). When reflection is activated,
\modelname~also runs faster and achieves higher performance than
AutoDrive-$R^{2}$-7B~\cite{yuan2026autodrive}.

\section{Conclusions}
This work presents Adversa-Plan, a framework for abductive real-crash elicitation in egocentric safe planning. Adversa-Plan builds a planning-guided crash memory from egocentric accident videos and uses scene-compatible crash causes to pair imagined risky actions with preventive responses for counterfactual planner optimization. Experiments show that Adversa-Plan achieves compelling results across multiple benchmarks. In the future, we will explore how agents can leverage real-world crash knowledge to scale safer and more interpretable autonomous driving.


{
    \small
    \bibliographystyle{ieeenat_fullname}
    \bibliography{main}
}


\end{document}

%% file: main.bib
@String(CVPR= {IEEE Conf. Comput. Vis. Pattern Recog.})

@String(ICCV= {Int. Conf. Comput. Vis.})

@String(ECCV= {Eur. Conf. Comput. Vis.})

@String(ICLR = {Int. Conf. Learn. Represent.})

@String(AAAI = {AAAI})

@String(CVPR  = {CVPR})

@String(ICCV  = {ICCV})

@String(ECCV  = {ECCV})

@String(ICLR  = {ICLR})

@article{yang2026evoad,
  title={EvoAD: Self-Evolving Autonomous Driving via Latent World-Model Guided Post-hoc Reflection},
  author={Yang, Junjie and Zhang, Qiming and Li, Yuyan and Shen, Shuqi and Huang, Yusong and Sheng, Yanggang and Xu, Wenpeng and Shi, Ziyi and Li, Tianshun and Chen, Yijie and others},
  journal={arXiv preprint arXiv:2610.23886},
  year={2026}
}

@article{DBLP:journals/tits/FangYQXY22,
  author    = {Jianwu Fang and
               Dingxin Yan and
               Jiahuan Qiao and
               Jianru Xue and
               Hongkai Yu},
  title     = {{DADA:} Driver Attention Prediction in Driving Accident Scenarios},
  journal   = {{IEEE} Trans. Intell. Transp. Syst.},
  volume    = {23},
  number    = {6},
  pages     = {4959--4971},
  year      = {2022},
}

@article{kakas1992abductive,
  title={Abductive logic programming},
  author={Kakas, Antonis C and Kowalski, Robert A. and Toni, Francesca},
  journal={Journal of Logic and Computation},
  volume={2},
  number={6},
  pages={719--770},
  year={1992},
}

@inproceedings{cox1986causes,
  title={Causes for events: their computation and applications},
  author={Cox, Philip T and Pietrzykowski, Tomasz},
  booktitle={International Conference on Automated Deduction},
  pages={608--621},
  year={1986},
}

@inproceedings{tarvainen2017mean,
  author       = {Antti Tarvainen and
                  Harri Valpola},
  title        = {Mean teachers are better role models: Weight-averaged consistency
                  targets improve semi-supervised deep learning results},
  booktitle    = {ICLR Workshop},
  year         = {2017},
}

@article{charoenpitaks2024exploring,
  title={Exploring the potential of multi-modal ai for driving hazard prediction},
  author={Charoenpitaks, Korawat and Nguyen, Van-Quang and Suganuma, Masanori and Takahashi, Masahiro and Niihara, Ryoma and Okatani, Takayuki},
  journal      = {{IEEE} Trans. Intell. Veh.},
  volume={10},
  number={1},
  pages={709--719},
  year={2024},
}

@inproceedings{suchan2025asp,
  title={ASP-driven visual commonsense: a general framework for reasoning about embodied interaction in the wild},
  author={Suchan, Jakob and Bhatt, Mehul and Monsen, Julius},
  booktitle={KR},
  volume={22},
  number={1},
  pages={632--642},
  year={2025}
}

@inproceedings{DBLP:journals/corr/abs-2212-09381,
  author    = {Jianwu Fang and
               Lei{-}Lei Li and
               Junfei Zhou and
               Junbin Xiao and
               Hongkai Yu and
               Chen Lv and
               Jianru Xue and
               Tat{-}Seng Chua},
  title     = {Abductive Ego-View Accident Video Understanding for Safe Driving Perception},
  booktitle={CVPR},
    pages        = {22030-22040},
  year={2024}
}

@article{dai2018tunneling,
  title={Tunneling neural perception and logic reasoning through abductive learning},
  author={Dai, Wang-Zhou and Xu, Qiu-Ling and Yu, Yang and Zhou, Zhi-Hua},
  journal={arXiv preprint arXiv:1802.01173},
  year={2018}
}

@inproceedings{hessel2022abduction,
  title={The abduction of sherlock holmes: A dataset for visual abductive reasoning},
  author={Hessel, Jack and Hwang, Jena D and Park, Jae Sung and Zellers, Rowan and Bhagavatula, Chandra and Rohrbach, Anna and Saenko, Kate and Choi, Yejin},
  booktitle={ECCV},
  pages={558--575},
  year={2022}
}

@inproceedings{liang2022visual,
  title={Visual abductive reasoning},
  author={Liang, Chen and Wang, Wenguan and Zhou, Tianfei and Yang, Yi},
  booktitle={CVPR},
  pages={15544--15554},
  year={2022},
}

@article{zeng2026futuresightdrive,
  title={Futuresightdrive: Thinking visually with spatio-temporal cot for autonomous driving},
  author={Zeng, Shuang and Chang, Xinyuan and Xie, Mengwei and Liu, Xinran and Bai, Yifan and Pan, Zheng and Xu, Mu and Wei, Xing},
  journal={NeurIPS},
  volume={38},
  pages={67299--67318},
  year={2026}
}

@inproceedings{xia2026drivelaw,
  title={Drivelaw: Unifying planning and video generation in a latent driving world},
  author={Xia, Tianze and Li, Yongkang and Zhou, Lijun and Yao, Jingfeng and Xiong, Kaixin and Sun, Haiyang and Wang, Bing and Ma, Kun and Chen, Guang and Ye, Hangjun and others},
  booktitle={CVPR},
  pages={39701--39712},
  year={2026}
}

@article{zhang2026reinforcing,
  title={Reinforcing End-to-End Autonomous Driving Safety via Negative-Aware Planning in a Unified World-Action Model},
  author={Zhang, Zihao and Zhang, Xinyu and Zeng, Bing and Chen, Xingyu and Li, Zhenning and Yu, Bin and Pu, Ziyuan},
  journal={arXiv:2611.08111},
  year={2026}
}

@inproceedings{zhang2025epona,
  title={Epona: Autoregressive diffusion world model for autonomous driving},
  author={Zhang, Kaiwen and Tang, Zhenyu and Hu, Xiaotao and Pan, Xingang and Guo, Xiaoyang and Liu, Yuan and Huang, Jingwei and Yuan, Li and Zhang, Qian and Long, Xiao-Xiao and others},
  booktitle={ICCV},
  pages={27220--27230},
  year={2025}
}

@article{wang2026wa,
  title={WA-JEPA: Rethinking the Video JEPA Paradigm for World-Action Modeling in Autonomous Driving},
  author={Wang, Xinlin and Xiang, Yujiao and Zhou, Yuheng and Wang, Jingqi and Huang, Minqing and Huang, Jiajie and Wei, Dongxu and Zhou, Tingguang and Wang, Xiyang and Chen, Gong and others},
  journal={arXiv preprint arXiv:2608.20974},
  year={2026}
}

@article{wang2026drive,
  title={Drive-jepa: Video jepa meets multimodal trajectory distillation for end-to-end driving},
  author={Wang, Linhan and Yang, Zichong and Bai, Chen and Zhang, Guoxiang and Liu, Xiaotong and Zheng, Xiaoyin and Long, Xiao-Xiao and Lu, Chang-Tien and Lu, Cheng},
  journal={arXiv preprint arXiv:2601.22032},
  year={2026}
}

@article{xu2026eponav2,
  title={EponaV2: Driving World Model with Comprehensive Future Reasoning},
  author={Xu, Jiawei and Zhong, Zhizhou and Shu, Zhijian and Jia, Mingkai and Li, Mingxiao and Bian, Jia-Wang and Zhang, Qian and Zhang, Kaicheng and Xie, Jin and Yang, Jian and others},
  journal={arXiv:2605.14696},
  year={2026}
}

@inproceedings{li2026drivevla,
  title={Drivevla-w0: World models amplify data scaling law in autonomous driving},
  author={Li, Yingyan and Shang, Shuyao and Liu, Weisong and Zhan, Bing and Wang, Haochen and Wang, Yuqi and Chen, Yuntao and Wang, Xiaoman and An, Yasong and Tang, Chufeng and others},
  booktitle={ICLR},
  volume={2026},
  pages={7890--7911},
  year={2026}
}

@article{liu2026driveworld,
  title={Driveworld-vla: Unified latent-space world modeling with vision-language-action for autonomous driving},
  author={Liu, Lin and Song, Ziying and Jia, Caiyan and Ye, Hangjun and Hao, Xiaoshuai and Chen, Long and others},
  journal={arXiv:2602.06521},
  year={2026}
}

@article{feng2025artemis,
  title={Artemis: Autoregressive end-to-end trajectory planning with mixture of experts for autonomous driving},
  author={Feng, Renju and Xi, Ning and Chu, Duanfeng and Wang, Rukang and Deng, Zejian and Wang, Anzheng and Lu, Liping and Wang, Jinxiang and Huang, Yanjun},
  journal      = {{IEEE} Robotics Autom. Lett.},
  volume={11},
  number={1},
  pages={226--233},
  year={2025},
}

@article{li2025hydra,
  title={Hydra-mdp++: Advancing end-to-end driving via expert-guided hydra-distillation},
  author={Li, Kailin and Li, Zhenxin and Lan, Shiyi and Xie, Yuan and Zhang, Zhizhong and Liu, Jiayi and Wu, Zuxuan and Yu, Zhiding and Alvarez, Jose M},
  journal={arXiv:2503.12820},
  year={2025}
}

@article{hong2026drivefuture,
  title={DriveFuture: Future-Aware Latent World Models for Autonomous Driving},
  author={Hong, Yufeng and Zhou, Xiaotian and Li, Yingyan and Zhou, Xiangpo and Liu, Lin and Luo, Yadan and Xu, Shaoqing and Yang, Lei and Song, Ziying},
  journal={arXiv:2605.09701},
  year={2026}
}

@inproceedings{wang2026beyond,
  title={Beyond imitation: Learning safe end-to-end autonomous driving from hard negatives},
  author={Wang, Junli and Hua, Zhihua and Liu, Xueyi and Xing, Zebin and Zhang, Wei and Ma, Kun and Chen, Guang and Ye, Hangjun and Chen, Long and Zhang, Qichao},
  booktitle={ECCV},
  pages={224--241},
  year={2026},
}

@article{sural2026drivesafer,
  title={DriveSafer: End-to-End Autonomous Driving with Safety Guidance},
  author={Sural, Shounak and Rajkumar, Raj},
  journal={arXiv preprint arXiv:2605.16737},
  year={2026}
}

@inproceedings{DBLP:conf/cvpr/LuoLCXLSYW26,
  author       = {Yuechen Luo and
                  Fang Li and
                  Qimao Chen and
                  Shaoqing Xu and
                  Jiaxin Liu and
                  Ziying Song and
                  Zhixin Yang and
                  Fuxi Wen},
  title        = {Unleashing {VLA} Potentials in Autonomous Driving via Explicit Learning
                  from Failures},
  booktitle    = {CVPR},
  pages        = {24833--24842},
  year         = {2026},
}

@article{xing2026drivevla,
  title={DriveVLA-M0: Failure-Aware Memory Augmentation for Autonomous Driving},
  author={Xing, Zebin and Zheng, Yupeng and Chen, Qiang and Wang, Linbo and Zhang, Yichen and Yang, Pengxuan and Wang, Junli and Qian, Deheng and Ye, Xiaoqing and Han, Junyu and others},
  journal={arXiv:2608.10413},
  year={2026}
}

@inproceedings{yuan2026autodrive,
  title={Autodrive-r$^2$: Incentivizing reasoning and self-reflection capacity for VLA model in autonomous driving},
  author={Yuan, Zhenlong and Qian, Chengxuan and Tang, Jing and Chen, Rui and Song, Zijian and Sun, Lei and Chu, Xiangxiang and Cai, Yujun and Zhang, Dapeng and Li, Shuo},
  booktitle={ICLR},
  volume={2026},
  pages={97934--97955},
  year={2026}
}

@article{luo2026reflect,
  title={Reflect-VLA: Internalizing Reflective Guidance via Dual-Path On-Policy Self-Distillation for Autonomous Driving},
  author={Luo, Yuechen and Chong, He and Li, Fang and Xu, Shaoqing and Zhang, Hexin and Zhang, Ruiqi and Song, Ziying and Yang, Lei and Yang, Zhi-Xin and Wen, Fuxi},
  journal={arXiv:2610.13453},
  year={2026}
}

@article{wan2025wan,
  title={Wan: Open and advanced large-scale video generative models},
  author={Wan, Team and Wang, Ang and Ai, Baole and Wen, Bin and Mao, Chaojie and Xie, Chen-Wei and Chen, Di and Yu, Feiwu and Zhao, Haiming and Yang, Jianxiao and others},
  journal={arXiv preprint arXiv:2503.20314},
  year={2025}
}

@article{bardes2024revisiting,
  author       = {Adrien Bardes and
                  Quentin Garrido and
                  Jean Ponce and
                  Xinlei Chen and
                  Michael Rabbat and
                  Yann LeCun and
                  Mido Assran and
                  Nicolas Ballas},
  title        = {Revisiting Feature Prediction for Learning Visual Representations
                  from Video},
  journal      = {Trans. Mach. Learn. Res.},
  volume       = {2024},
  year         = {2024},
}

@article{yang2025qwen3,
  title={Qwen3 technical report},
  author={Yang, An and Li, Anfeng and Yang, Baosong and Zhang, Beichen and Hui, Binyuan and Zheng, Bo and Yu, Bowen and Gao, Chang and Huang, Chengen and Lv, Chenxu and others},
  journal={arXiv:2505.09388},
  year={2025}
}

@article{assran2025v,
  title={{V-JEPA 2}: Self-supervised video models enable understanding, prediction and planning},
  author={Assran, Mido and Bardes, Adrien and Fan, David and Garrido, Quentin and Howes, Russell and Muckley, Matthew and Rizvi, Ammar and Roberts, Claire and Sinha, Koustuv and Zholus, Artem and others},
  journal={arXiv preprint arXiv:2506.09985},
  year={2025}
}

@article{tian2026safealign,
  title={SafeAlign-VLA: A Negative-Enhanced Safe Alignment Framework for Risk-Aware Autonomous Driving},
  author={Tian, Kefei and Lian, Yuansheng and Yang, Kai and Chen, Xiangdong and Li, Shen},
  journal={arXiv preprint arXiv:2605.19524},
  year={2026}
}

@inproceedings{chen2025drivinggpt,
  title={Drivinggpt: Unifying driving world modeling and planning with multi-modal autoregressive transformers},
  author={Chen, Yuntao and Wang, Yuqi and Zhang, Zhaoxiang},
  booktitle={ICCV},
  pages={26890--26900},
  year={2025},
}

@inproceedings{zhu2026astra,
  title={Astra: General interactive world model with autoregressive denoising},
  author={Zhu, Yixuan and Feng, Jiaqi and Zheng, Wenzhao and Gao, Yuan and Tao, Xin and Wan, Pengfei and Lu, Jiwen and Zhou, Jie},
  booktitle={ICLR},
  volume={2026},
  pages={79167--79184},
  year={2026}
}

@article{agarwal2026cosmos,
  title={Cosmos 3: Omnimodal world models for physical ai},
  author={Agarwal, Niket and Ali, Arslan and Allen, Jon and Antolini, Martin and Aubame, Adeline and Azzolini, Alisson and Bai, Junjie and Bala, Maciej and Balaji, Yogesh and Bapst, Josh and others},
  journal={arXiv preprint arXiv:2606.02800},
  year={2026}
}

@article{sun2026risk,
  title={Risk-Aware World Model Predictive Control for Generalizable End-to-End Autonomous Driving},
  author={Sun, Jiangxin and Xue, Feng and Long, Teng and Liu, Chang and Hu, Jian-Fang and Zheng, Wei-Shi and Sebe, Nicu},
  journal={arXiv preprint arXiv:2602.23259},
  year={2026}
}

@article{guo2026correctionplanner,
  title={CorrectionPlanner: Self-Correction Planner with Reinforcement Learning in Autonomous Driving},
  author={Guo, Yihong and Ye, Dongqiangzi and Chen, Sijia and Liu, Anqi and Liu, Xianming},
  journal={arXiv preprint arXiv:2603.15771},
  year={2026}
}

@article{gui2026bridging,
  title={Bridging scene generation and planning: Driving with world model via unifying vision and motion representation},
  author={Gui, Xingtai and Zhang, Meijie and Yan, Tianyi and Han, Wencheng and Gong, Jiahao and Tan, Feiyang and Xu, Cheng-zhong and Shen, Jianbing},
  journal={arXiv preprint arXiv:2603.14948},
  year={2026}
}

@article{le2025finding,
  title={Finding the trigger: Causal abductive reasoning on video events},
  author={Le, Thao Minh and Le, Vuong and Do, Kien and Gupta, Sunil and Venkatesh, Svetha and Tran, Truyen},
  journal={arXiv preprint arXiv:2501.09304},
  year={2025}
}

@article{DBLP:journals/pami/LiFXYLXLC26,
  author       = {Lei{-}Lei Li and
                  Jianwu Fang and
                  Junbin Xiao and
                  Hongkai Yu and
                  Chen Lv and
                  Jianru Xue and
                  Zhengguo Li and
                  Tat{-}Seng Chua},
  title        = {ADVersa: Abductive Driving Accident Video Understanding},
  journal      = {{IEEE} Trans. Pattern Anal. Mach. Intell.},
  volume       = {48},
  number       = {6},
  pages        = {6980--6998},
  year         = {2026},
}

@article{zhou2025hugsim,
  author       = {Hongyu Zhou and
                  Longzhong Lin and
                  Jiabao Wang and
                  Yichong Lu and
                  Dongfeng Bai and
                  Bingbing Liu and
                  Yue Wang and
                  Andreas Geiger and
                  Yiyi Liao},
  title        = {{HUGSIM:} {A} Real-Time, Photo-Realistic and Closed-Loop Simulator
                  for Autonomous Driving},
  journal      = {{IEEE} Trans. Pattern Anal. Mach. Intell.},
  volume       = {48},
  number       = {4},
  pages        = {4673--4691},
  year         = {2026},
}

@inproceedings{li2025causal,
  title={Causal-entity reflected egocentric traffic accident video synthesis},
  author={Li, Lei-Lei and Fang, Jianwu and Xiao, Junbin and Pang, Shanmin and Yu, Hongkai and Lv, Chen and Xue, Jianru and Chua, Tat-Seng},
  booktitle={ICCV},
  pages={11208--11218},
  year={2025},
}

@inproceedings{yao2026drivesuprim,
  title={Drivesuprim: Towards precise trajectory selection for end-to-end planning},
  author={Yao, Wenhao and Li, Zhenxin and Lan, Shiyi and Wang, Zi and Sun, Xinglong and Alvarez, Jose M and Wu, Zuxuan},
  booktitle={AAAI},
  volume={40},
  number={14},
  pages={11910--11918},
  year={2026}
}

@inproceedings{sun2026sparsedrivev2,
  title={Sparsedrivev2: Scoring is all you need for end-to-end autonomous driving},
  author={Sun, Wenchao and Lin, Xuewu and Chen, Keyu and Pei, Zixiang and Li, Xiang and Shi, Yining and Zheng, Sifa},
  booktitle={ECCV},
  pages={446--463},
  year={2026},
}

@article{zou2025diffusiondrivev2,
  title={Diffusiondrivev2: Reinforcement learning-constrained truncated diffusion modeling in end-to-end autonomous driving},
  author={Zou, Jialv and Chen, Shaoyu and Liao, Bencheng and Zheng, Zhiyu and Song, Yuehao and Zhang, Lefei and Zhang, Qian and Liu, Wenyu and Wang, Xinggang},
  journal={arXiv:2512.07745},
  year={2025}
}

@article{ho2020denoising,
  title={Denoising diffusion probabilistic models},
  author={Ho, Jonathan and Jain, Ajay and Abbeel, Pieter},
  journal={NeurIPS},
  volume={33},
  pages={6840--6851},
  year={2020}
}

@inproceedings{xu2026wam,
  title={Wam-flow: Parallel coarse-to-fine motion planning via discrete flow matching for autonomous driving},
  author={Xu, Yifang and Cui, Jiahao and Zhu, Zhihao and Shang, Hanlin and Luan, Shan and Xu, Mingwang and Cai, Feipeng and Zhang, Neng and Li, Yaoyi and Cai, Jia and others},
  booktitle={CVPR},
  pages={24918--24928},
  year={2026}
}

@article{huang2026coworld,
  title={Coworld-vla: Thinking in a multi-expert world model for autonomous driving},
  author={Huang, Minqing and Xiang, Yujiao and Liang, Zihan and Huang, Jiajie and Wang, Jingqi and Zhou, Yuheng and Xu, Zhi and Tan, Feiyang and Zhou, Hangning and Yang, Mu and others},
  journal={arXiv:2605.10426},
  year={2026}
}

@article{xu2025wam,
  title={Wam-diff: A masked diffusion vla framework with moe and online reinforcement learning for autonomous driving},
  author={Xu, Mingwang and Cui, Jiahao and Cai, Feipeng and Shang, Hanlin and Zhu, Zhihao and Luan, Shan and Xu, Yifang and Zhang, Neng and Li, Yaoyi and Cai, Jia and others},
  journal={arXiv:2512.11872},
  year={2025}
}

@inproceedings{xiong2026recogdrive,
  title={Recogdrive: A reinforced cognitive framework for end-to-end autonomous driving},
  author={Xiong, Kaixin and Guo, Xiangyu and Li, Fang and Yan, Sixu and Xu, Gangwei and Zhou, Lijun and Chen, Long and Sun, Haiyang and Wang, Bing and Ma, Kun and others},
  booktitle={ICLR},
  volume={2026},
  pages={157518--157556},
  year={2026}
}

@article{wang2026latent,
  title={Latent-wam: Latent world action modeling for end-to-end autonomous driving},
  author={Wang, Linbo and Zheng, Yupeng and Chen, Qiang and Li, Shiwei and Zhang, Yichen and Xing, Zebin and Zhang, Qichao and Li, Xiang and Qian, Deheng and Yang, Pengxuan and others},
  journal={arXiv:2603.24581},
  year={2026}
}

@article{yao2026discrete,
  title={Discrete-WAM: Unified Discrete Vision-Action Token Editing for World-Policy Learning},
  author={Yao, Ziyang and Liu, Haochen and Jiang, Yuncheng and Zhu, Zeyu and Guo, Zibin and Wang, Jingru and Liu, Tianle and Cui, Jianwei and Yang, Kuiyuan and Xie, Hongwei and others},
  journal={arXiv:2606.05645},
  year={2026}
}

@inproceedings{liu2026guideflow,
  title={Guideflow: Constraint-guided flow matching for planning in end-to-end autonomous driving},
  author={Liu, Lin and Jia, Caiyan and Yu, Guanyi and Song, Ziying and Li, JunQiao and Jia, Feiyang and Wu, Peiliang and Hao, Xiaoshuai and Luo, Yadan},
  booktitle={CVPR},
  pages={3719--3728},
  year={2026}
}

@InProceedings{Li_2026_CVPR,
  author = {Li, Jingyu and Wu, Junjie and Hu, Dongnan and Huang, Xiangkai and Sun, Bin and Hao, Zhihui and Lang, Xianpeng and Zhu, Xiatian and Zhang, Li},
  title = {SGDrive: Scene-to-Goal Hierarchical World Cognition for Autonomous Driving},
  booktitle = {CVPR},
  year = {2026},
  pages = {4032-4042}
}

@inproceedings{pmlr-v306-shang26f,
  title = {{D}yn{VLA}: Learning World Dynamics for Action Reasoning in Autonomous Driving},
  author = {Shang, Shuyao and Zhan, Bing and Yan, Yunfei and Wang, Yuqi and Li, Yingyan and An, Yasong and Wang, Xiaoman and Liu, Jierui and Hou, Lu and Fan, Lue and Zhang, Zhaoxiang and Tan, Tieniu},
  booktitle = {ICML},
  pages = {110028--110045},
  year = {2026},
}

@inproceedings{liu2026driveva,
  title={Driveva: Video action models are zero-shot drivers},
  author={Liu, Mengmeng and Zhang, Diankun and Liu, Jiuming and Cui, Jianfeng and Xie, Hongwei and Chen, Guang and Ye, Hangjun and Yang, Michael Ying and Nex, Francesco and Cheng, Hao},
  booktitle={ECCV},
  pages={315--335},
  year={2026},
  organization={Springer}
}

@article{li2026metis,
  title={Metis: A Generalizable and Efficient World-Action Model for Autonomous Driving and Urban Navigation},
  author={Jingyu Li and Zhe Liu and Dongnan Hu and Junjie Wu and Zipei Ma and Wenxiao Wu and Chao Han and Zhihui Hao and Zhikang Liu and Kun Zhan and Jiankang Deng and Xiatian Zhu and Li Zhang},
  year={2026},
   journal={arXiv:2606.15869},
}

@inproceedings{dang2026drivefine,
  title={Drivefine: Refining-augmented masked diffusion vla for efficient and robust driving},
  author={Dang, Chenxu and Ang, Sining and Li, Yongkang and Tian, Haochen and Wang, Jie and Li, Guang and Ye, Hangjun and Ma, Jie and Chen, Long and Wang, Yan},
  booktitle={ECCV},
  pages={412--429},
  year={2026},
  organization={Springer}
}

@article{shi2026drivewam,
  title={DriveWAM: Video Generative Priors Enable Scalable World-Action Modeling for Autonomous Driving},
  author={Shi, Chen and Xu, Jinrui and Shi, Shaoshuai and Sheng, Kehua and Zhang, Bo and Jiang, Li},
  journal={arXiv:2605.28544},
  year={2026}
}

@article{yang2026dreamerad,
  title={Dreamerad: Efficient reinforcement learning via latent world model for autonomous driving},
  author={Yang, Pengxuan and Zheng, Yupeng and Qian, Deheng and Xing, Zebin and Zhang, Qichao and Wang, Linbo and Zhang, Yichen and Guo, Shaoyu and Xia, Zhongpu and Chen, Qiang and others},
  journal={arXiv:2603.24587},
  year={2026}
}

@inproceedings{DBLP:conf/cvpr/LiaoCY0WYZLZZW25,
  author       = {Bencheng Liao and
                  Shaoyu Chen and
                  Haoran Yin and
                  Bo Jiang and
                  Cheng Wang and
                  Sixu Yan and
                  Xinbang Zhang and
                  Xiangyu Li and
                  Ying Zhang and
                  Qian Zhang and
                  Xinggang Wang},
  title        = {DiffusionDrive: Truncated Diffusion Model for End-to-End Autonomous
                  Driving},
  booktitle    = {CVPR},
  pages        = {12037--12047},
  publisher    = {Computer Vision Foundation / {IEEE}},
  year         = {2025},
}

@inproceedings{kirby2026driving,
  title={Driving on registers},
  author={Kirby, Ellington and Boulch, Alexandre and Xu, Yihong and Yin, Yuan and Puy, Gilles and Zablocki, {\'E}loi and Bursuc, Andrei and Gidaris, Spyros and Marlet, Renaud and Bartoccioni, Florent and others},
  booktitle={CVPR},
  pages={32058--32069},
  year={2026}
}

@article{yao2022dota,
  author       = {Yu Yao and
                  Xizi Wang and
                  Mingze Xu and
                  Zelin Pu and
                  Yuchen Wang and
                  Ella M. Atkins and
                  David J. Crandall},
  title        = {DoTA: Unsupervised Detection of Traffic Anomaly in Driving Videos},
  journal      = {{IEEE} Trans. Pattern Anal. Mach. Intell.},
  volume       = {45},
  number       = {1},
  pages        = {444--459},
  year         = {2023},
}

@inproceedings{wang2026vggtomega,
  title={{VGGT}-{$\Omega$}},
  author={Wang, Jianyuan and Chen, Minghao and Zhang, Shangzhan and Karaev, Nikita and Sch{\"o}nberger, Johannes and Labatut, Patrick and Bojanowski, Piotr and Novotny, David and Vedaldi, Andrea and Rupprecht, Christian},
  booktitle={CVPR},
  pages        = {21486--21499},
  year={2026}
}

@inproceedings{DBLP:conf/nips/DaiX0Z19,
  author       = {Wang{-}Zhou Dai and
                  Qiu{-}Ling Xu and
                  Yang Yu and
                  Zhi{-}Hua Zhou},
   title        = {Bridging Machine Learning and Logical Reasoning by Abductive Learning},
  booktitle    = {NeurIPS},
  pages        = {2811--2822},
  year         = {2019},
}

@inproceedings{DBLP:conf/nips/DaunerHLWHY0GI024,
  author       = {Daniel Dauner and
                  Marcel Hallgarten and
                  Tianyu Li and
                  Xinshuo Weng and
                  Zhiyu Huang and
                  Zetong Yang and
                  Hongyang Li and
                  Igor Gilitschenski and
                  Boris Ivanovic and
                  Marco Pavone and
                  Andreas Geiger and
                  Kashyap Chitta},
   title        = {{NAVSIM:} Data-Driven Non-Reactive Autonomous Vehicle Simulation and
                  Benchmarking},
  booktitle    = {NeurIPS},
  year         = {2024},
}

@inproceedings{DBLP:conf/icra/KarnchanachariG24,
  author       = {Napat Karnchanachari and
                  Dimitris Geromichalos and
                  Kok Seang Tan and
                  Nanxiang Li and
                  Christopher Eriksen and
                  Shakiba Yaghoubi and
                  Noushin Mehdipour and
                  Gianmarco Bernasconi and
                  Whye Kit Fong and
                  Yiluan Guo and
                  Holger Caesar},
  title        = {Towards learning-based planning: The nuPlan benchmark for real-world
                  autonomous driving},
  booktitle    = {ICRA},
  year         = {2024},
}

@inproceedings{DBLP:conf/aaai/HuD0Z25,
  author       = {Wen{-}Chao Hu and
                  Wang{-}Zhou Dai and
                  Yuan Jiang and
                  Zhi{-}Hua Zhou},
   title        = {Efficient Rectification of Neuro-Symbolic Reasoning Inconsistencies
                  by Abductive Reflection},
  booktitle    = {AAAI},
pages        = {17333--17341},
  year         = {2025},
}

@inproceedings{hu2023planning,
  title={Planning-oriented autonomous driving},
  author={Hu, Yihan and Yang, Jiazhi and Chen, Li and Li, Keyu and Sima, Chonghao and Zhu, Xizhou and Chai, Siqi and Du, Senyao and Lin, Tianwei and Wang, Wenhai and others},
  booktitle={CVPR},
  pages={17853--17862},
  year={2023},
}

@inproceedings{jiang2023vad,
  title={Vad: Vectorized scene representation for efficient autonomous driving},
  author={Jiang, Bo and Chen, Shaoyu and Xu, Qing and Liao, Bencheng and Chen, Jiajie and Zhou, Helong and Zhang, Qian and Liu, Wenyu and Huang, Chang and Wang, Xinggang},
  booktitle={ICCV},
  pages={8306--8316},
  year={2023},
}

@inproceedings{DBLP:conf/cvpr/KimOYSKC26,
  author       = {Jungho Kim and
                  Jiyong Oh and
                  Seunghoon Yu and
                  Hongjae Shin and
                  Donghyuk Kwak and
                  Jun Won Choi},
  title        = {SafeDrive: Fine-Grained Safety Reasoning for End-to-End Driving in
                  a Sparse World},
  booktitle    = {CVPR},
  pages        = {24854--24864},
  year         = {2026},
}

@misc{jordan2024muon,
  author       = {Keller Jordan and Yuchen Jin and Vlado Boza and You Jiacheng and
                  Franz Cesista and Laker Newhouse and Jeremy Bernstein},
  title        = {Muon: An optimizer for hidden layers in neural networks},
  year         = {2024},
  url          = {https://kellerjordan.github.io/posts/muon/}
}

@article{loshchilov2017fixing,
  title={Fixing weight decay regularization in adam},
  author={Loshchilov, Ilya and Hutter, Frank and others},
  journal={arXiv:1711.05101},
  volume={5},
  number={5},
  pages={5},
  year={2017}
}

@inproceedings{mao2024agentdriver,
  title = {A Language Agent for Autonomous Driving},
  author = {Mao, Jiageng and Ye, Junjie and Qian, Yuxi and Pavone, Marco and Wang, Yue},
  booktitle = {Conference on Language Modeling},
  year = {2024},
  url = {https://arxiv.org/abs/2311.10813}
}

@inproceedings{yuan2026autodriver2,
  title = {{AutoDrive-R$^2$}: Incentivizing Reasoning and Self-Reflection Capacity for {VLA} Model in Autonomous Driving},
  author = {Yuan, Zhenlong and Qian, Chengxuan and Tang, Jing and Chen, Rui and Song, Zijian and Sun, Lei and Chu, Xiangxiang and Cai, Yujun and Zhang, Dapeng and Li, Shuo},
  booktitle = {ICLR},
  year = {2026}
  }

@inproceedings{peng2025counterfactualvla,
  title={Counterfactual vla: Self-reflective vision-language-action model with adaptive reasoning},
  author={Peng, Zhenghao and Ding, Wenhao and You, Yurong and Chen, Yuxiao and Luo, Wenjie and Tian, Thomas and Cao, Yulong and Sharma, Apoorva and Xu, Danfei and Ivanovic, Boris and others},
  booktitle={CVPR},
  pages={4022--4031},
  year={2026}
}

@article{chen2026irrdrive,
  title={Intend, Reflect, Refine: An Adaptive Multimodal Reflection Framework for Autonomous Driving},
  author={Chen, Zisheng and Qiu, Yuping and Han, Jianhua and Tang, Tao and Chen, Xiuwei and Zhang, Likui and Chen, Ying-Cong and Xu, Hang and Liang, Xiaodan},
  journal={arXiv preprint arXiv:2606.22913},
  year={2026}
}

@article{ma2025leapvad,
  author       = {Yukai Ma and
                  Tiantian Wei and
                  Naiting Zhong and
                  Jianbiao Mei and
                  Tao Hu and
                  Licheng Wen and
                  Xuemeng Yang and
                  Botian Shi and
                  Yong Liu},
  title        = {LeapVAD: {A} Leap in Autonomous Driving via Cognitive Perception and
                  Dual-Process Thinking},
  journal      = {{IEEE} Trans. Neural Networks Learn. Syst.},
  volume       = {37},
  number       = {4},
  pages        = {1963--1977},
  year         = {2026},
}

@article{zhang2026cognidrive,
  title = {Autonomous driving system based on dual process theory and deliberate practice theory},
  author = {Zhang, Xiao and Hu, Tianyu and Lyu, Juntao and Liu, Qiankun and Zhao, Qianchuan and Li, Mingyi and Li, Kang and Han, Songde and Chen, Jiansheng and Ma, Huimin},
  journal = {Nature Communications},
  volume = {17},
  pages = {5592},
  year = {2026},
}

@inproceedings{cui2026coopreflect,
  title={Coopreflect: Towards natural language communication for cooperative autonomous driving via multi-agent learning},
  author={Cui, Jiaxun and Tang, Chen and Holtz, Jarrett and Nguyen, Janice and Allievi, Alessandro G and Qiu, Hang and Stone, Peter},
booktitle    = {AAMAS},
  pages        = {744--752},
  year         = {2026},
}

@article{wang2026reflectdrive,
  title={ReflectDrive-2: Reinforcement-Learning-Aligned Self-Editing for Discrete Diffusion Driving},
  author={Wang, Huimin and Wang, Yue and Cui, Bihao and Li, Pengxiang and Lu, Ben and Wang, Mingqian and Wang, Tong and Tang, Chuan and Zhang, Teng and Zhan, Kun},
  journal={arXiv preprint arXiv:2605.04647},
  year={2026}
}

@inproceedings{li2026discrete,
  title     = {Discrete Diffusion for Reflective Vision-Language-Action Models in Autonomous Driving},
  author    = {Li, Pengxiang and Zheng, Yinan and Wang, Yue and Wang, Huimin and Zhao, Hang and Liu, Jingjing and Zhan, Xianyuan and Zhan, Kun and Lang, Xianpeng},
  booktitle = {ICLR},
  year      = {2026}
}

@inproceedings{wen2024dilu,
  title={Dilu: A knowledge-driven approach to autonomous driving with large language models},
  author={Wen, Licheng and Fu, Daocheng and Li, Xin and Cai, Xinyu and Ma, Tao and Cai, Pinlong and Dou, Min and Shi, Botian and He, Liang and Qiao, Yu},
  booktitle={ICLR},
  volume={2024},
  pages={34503--34522},
  year={2024},
}

@article{yuan2026suv,
  title={{SUV}: Future scene understanding as video generation for end-to-end driving},
  author={Yuan, Yibo and Fu, Jiacheng and Zhu, Jiangtong and Li, Yi and Han, Jianhua and Tian, Meng and Liu, Zhuohan and Xiong, Zhiwei and Xu, Hang and Fang, Jianwu and others},
  journal={arXiv preprint arXiv:2608.03084},
  year={2026}
}
